%% file: main.tex
\documentclass{article} %
\usepackage{iclr2027_conference,times}
\usepackage{amsmath}
\usepackage{amssymb}
\usepackage[hidelinks]{hyperref}
\usepackage{cleveref}
\usepackage{enumitem}
\usepackage{microtype}
\usepackage{nicefrac}
\usepackage{bigints}
\newcommand{\inprob}{\overset{p}{\to}}

\crefname{claim}{claim}{claims}
\crefname{assumption}{assumption}{assumptions}

\input{math_commands.tex}

\usepackage{amsthm}
\usepackage{thmtools}
\usepackage{thm-restate}
\usepackage{needspace}
\usepackage{url}
\usepackage{minitoc}

\newcommand{\hiddenpart}{%
  \refstepcounter{part}%
  \stepcounter{ptc}%
  \addcontentsline{toc}{part}{}%
}

\crefname{property}{property}{properties}
\Crefname{property}{Property}{Properties}

\newcommand{\dif}[1]{\ensuremath{\operatorname{d}\!{#1}}}
\newcommand{\diag}{\ensuremath{\operatorname{diag}}}

\usepackage{mathtools}
\newcommand{\defeq}{\vcentcolon=}
\newcommand{\eqdef}{=\vcentcolon}
\newcommand{\Loss}{\mathcal{L}}
\newcommand{\nleft}{\mathopen{}\mathclose\bgroup\left}
\newcommand{\nright}{\aftergroup\egroup\right}
\NewDocumentCommand{\paren}{sm}{\IfBooleanTF{#1}{(#2)}{\nleft(#2\nright)}}
\NewDocumentCommand{\parenbig}{m}{\bigl(#1\bigr)}
\NewDocumentCommand{\parenbigg}{m}{\biggl(#1\biggr)}

\NewDocumentCommand{\parenBigg}{m}{\Biggl(#1\Biggr)}

\NewDocumentCommand{\absbigg}{m}{\biggl\vert#1\biggr\vert}

\NewDocumentCommand{\parens}{sm}{\IfBooleanTF{#1}{(#2)}{\nleft(#2\nright)}}
\NewDocumentCommand{\braces}{sm}{\IfBooleanTF{#1}{\{#2\}}{\nleft\{#2\nright\}}}
\NewDocumentCommand{\brackets}{sm}{\IfBooleanTF{#1}{[#2]}{\nleft[#2\nright]}}
\NewDocumentCommand{\abs}{sm}{\IfBooleanTF{#1}{\lvert#2\rvert}{\nleft\lvert#2\nright\rvert}}
\NewDocumentCommand{\norm}{sm}{\IfBooleanTF{#1}{\lVert#2\rVert}{\nleft\lVert#2\nright\rVert}}
\newcommand{\cond}{\,|\,}
\newcommand{\aligns}[1]{\begin{align*}#1\end{align*}}
\newcommand{\alignn}[1]{\begin{align}#1\end{align}}
\newcommand{\setW}{\mathcal{W}}

\usepackage{afterpage}
\usepackage{placeins}

\AtEveryBibitem{%
  \clearlist{address}
  \clearfield{date}
  \clearfield{eprint}
  \clearfield{isbn}
  \clearfield{issn}
  \clearlist{location}
  \clearfield{month}
  \ifentrytype{book}{}{%
    \clearname{editor}
    \clearlist{publisher}
  }
}

\title{The Cross-Entropy Gap: Scaling Laws for Sign Descent and Gradient Descent}

\author{Ad\'elie Benhaim${}^\dagger$, Francis Bach, Frederik Kunstner \\
INRIA, \'Ecole Normale Sup\'erieure, PSL Research University, Paris, France\\
$\dagger$ \'Ecole Polytechnique, Paris, France \\
\texttt{adelie.benhaim@polytechnique.edu} \\
\texttt{francis.bach@inria.fr} \\
\texttt{frederik.kunstner@inria.fr} 
}

\definecolor{diffs}{HTML}{326FC0}

\AtEveryBibitem{%
	\clearlist{address}
	\clearfield{eprint}
	\clearfield{isbn}
	\clearfield{issn}
	\clearlist{location}
	\clearfield{month}
	\clearfield{series}
 \ifentrytype{book}{}{%
	\clearlist{publisher}
	\clearname{editor}
 }
}

\iclrfinalcopy %
\begin{document}
\maketitle
\lhead{Preprint}

\doparttoc
\faketableofcontents
\hiddenpart

\begin{abstract}
Adam is currently one of the most used optimizers in deep learning, 
yet our understanding of why it performs well is incomplete. 
We investigate a simple setting, 
but one that is rich enough to explain the key advantage 
of sign-like algorithms such as Adam
in the presence of heavy-tailed data.
We study gradient descent and sign descent, 
as a simplified form of Adam,
on a linear bigram model with Zipfian token frequencies,~$\pi_k \propto 1/k$ for the $k$-th token,
using the cross-entropy loss. 
Although widely used in practice, 
the cross-entropy loss remains hard to analyze in theory 
and exact asymptotic results are rare outside restrictive settings. 
To address this, we introduce a two-stage reduction of independent interest: 
gradient descent can be approximated by gradient flow despite a diverging step-size,
and this flow can be approximated by an exponential flow
which decouples the coordinates and allows closed-form trajectories. 
For sign descent,
we use a fixed step-size that balances 
fast initial progress and small oscillations near the minimum,
{and simplify the analysis by modeling the oscillations 
as independent uniform variables, which matches experimental results.}
{With this method, we show that the number of iterations
required to reach a relative error of $\varepsilon$ 
approaches $d^2$ at high accuracy for gradient descent, 
while sign descent has only a logarithmic dependence on the vocabulary size $d$ 
under our random residual model.}
This gives a strong advantage to sign descent on language tasks 
and confirms empirically observed behavior. 
Our predictions are verified on synthetic data and~on~OpenWebText.
\end{abstract}

\section{Introduction}

Adam \citep{kingma2015adam} is the default optimizer 
for training large language models 
as it outperforms stochastic gradient descent 
in these settings~\citep{zhang2020why,kunstner2023noise}.
Recent work suggests that heavy-tailed imbalance 
in the distribution of the tokens results 
in imbalanced gradient magnitudes across parameters associated with different tokens~\citep{kunstner2024heavytailed}.
The coordinate-wise sign-like normalization
of Adam has been proposed as the key mechanism 
for its benefit~\citep{pmlr-v80-balles18a, pmlr-v80-bernstein18a,kunstner2023noise}.

\begin{figure}[t]
    \centering
    \vspace{-1em}
    {\includegraphics[width=\textwidth]{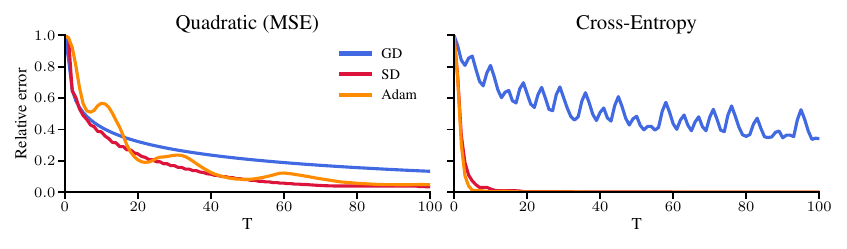}}
    \vspace{-2.5em}
    \caption{
        \textbf{The gap between GD and SD 
        is much larger under cross-entropy loss}
        than under quadratic loss. 
        Linear bigram model, $d = 1\,000$ words,
        step-size tuned by grid search for a~budget~$T\!$.
    }
    \label{fig:optim_quad_vs_ce}
\end{figure}

The benefit of the sign-like normalization with heavy-tailed tokens
has been provably established on a linear bigram model 
with Zipfian token frequencies~$\pi_k\propto 1/k$
under the quadratic loss as the vocabulary size $d$ grows~\citep{kunstner2025scaling}.
Their results show that gradient descent (GD) 
requires on the order of $t \sim d$ iterations to reach a small relative error,
while sign descent (SD) needs only \smash{$t \sim \sqrt{d}$}.
However, this analysis only holds for the quadratic loss, 
while classification problems are typically trained with the cross-entropy loss.
Under cross-entropy, \citet{kunstner2025scaling} observed a
substantially larger gap between SD and GD than on the quadratic loss,
which we reproduce in \Cref{fig:optim_quad_vs_ce};
GD is slower on the cross-entropy loss,
while SD is faster, leading to a larger gap between the two methods.
Describing the dynamics of gradient descent on the cross-entropy loss is still open,
because the softmax function couples the weights together,
making it impossible to derive a closed-form expression for the iterates.
Analyses of the dynamics of gradient descent on the cross-entropy 
loss therefore typically describe 
the asymptotic behavior of the margins~\citep[e.g., ][]{soudry2018the}
or rely on simplified models~\citep[e.g., ][]{cabannes2024learning}.

\subsection{Contributions}

The objective of this work is to characterize
the performance gap between GD and SD on the bigram model with cross-entropy loss. 
We derive scaling laws that show that 
the number of iterations~$T$ required to reach 
a relative error of~$\varepsilon$ can scale like $d^2$ for GD,
while scaling only logarithmically~for~SD.
\begin{table}[!ht]
    \centering
    \setlength{\tabcolsep}{10pt}
    \begin{tabular}{lccl}
        \toprule
        & \textbf{GD} & \textbf{SD} & \\
        \midrule
        \textbf{Quadratic} &
        $d$ &
        $\displaystyle  \sqrt{{d} / {\varepsilon}}$ 
        &
        \citep{kunstner2025scaling}
        \\[.5em]
        \textbf{Cross-entropy} &
        $ d^2$ &
        $\displaystyle  \sqrt{\log(d) / \varepsilon}$ &
        This paper
        \\ 
        \bottomrule
    \end{tabular}
    \caption{
        {
        Asymptotic scaling of GD and SD as $d\to\infty$.
        The dimension dependence for GD is \smash{$d^{f(\epsilon)}$}
        with $f(\epsilon)\to 1$ for quadratic loss 
        and $f(\epsilon)\to 2$ for the cross-entropy loss,
        both as $\epsilon\to 0$,
        while the SD result for cross-entropy holds for $T\gg\log(d)$
        under a random residual model simplification.
        }
    }
\end{table}

The main technical tool we introduce 
for the analysis of gradient descent
is a reduction of the dynamics on the cross-entropy loss
to the gradient flow on a decoupled system 
where the softmax is replaced by a simple exponential, 
leading to closed-form trajectories.
This result is based on the large-$d$ limit 
and the heavy-tailedness of the distribution over classes, 
which may be of interest to other applications 
of the cross-entropy loss.

For sign descent, good performance requires a step-size 
that is large enough to make fast progress initially,
but small enough to avoid large oscillations near the minimum.
We use a heuristic to select a constant step-size as a function of $d$ and $T$,
motivated by a flow analysis of the dynamics.
To analyze the oscillatory phase, we model the oscillations as a random i.i.d. process.
While too strong an assumption to be a formal proof,
the predictions from the random model are consistent with simulation results
and lead to simple proofs of the dimension and horizon dependence.

Our results take the form of the following asymptotic equivalence.

%
%
%
%
%

\noindent\textbf{Informal theorem.} 
\textit{
On the linear bigram model described in the next section,
as the vocabulary size $d \to \infty$, 
after $T$ steps of gradient descent (GD) or sign descent (SD) 
the excess loss $\Loss(T) - \Loss^*$
where $\Loss^*$ is the optimal loss,
behaves asymptotically as follows.}
\begin{align*}
    \text{For GD, } 
    \text{ after } &T = \floor{d^{\tau}} \text{ steps}, 
    &
    \Loss(T) - \Loss^* 
    &\sim 
    \frac{(2-\tau)^3}{3} \, \parenbig{\Loss(0) - \Loss^*},
    \text{ for } \tau \in [1, 2). 
    \\[1.0ex]
    \text{For SD, } 
    \text{ after } &T \gg \log(d) \text{ steps}, \quad
    &\Loss(T) - \Loss^* 
    &\sim 
    \frac{\log(d)}{12 T^2} \, (\Loss(0) - \Loss^*).
\end{align*}
\textit{%
The results depend on a specific choice of constant step-size,
and a random residual model for sign descent.
The cases~$\tau \in [0,1]$ for gradient descent, 
and~$T$ independent of $d$ for sign descent,
are covered in \Cref{thm:gf_limit,thm:sd_general},~respectively.}

The resulting scaling laws are verified against
empirical results on synthetic data, 
and real data from OpenWebText~\citep{gokaslan2019openwebtext}.

\subsection{Related Work}

\textbf{Adam and SGD}.
Multiple explanations have been proposed to explain the benefits
of Adam over SGD.
For example, the heavy-tailed noise hypothesis of~\citet{zhang2020why}
suggests clipping and adaptive methods help in mitigating outliers,
but the performance gap
persists under deterministic training~\citep{kunstner2023noise}
and disappears with a small batch size~\citep{sreckovic2025is,marek2025small}.
This motivates deterministic explanations, 
such as ill-conditioning seen in the heterogeneity of the Hessian~\citep{zhang2024whytransformersadam},
and especially in the last layer with imbalanced classes~\citep{dong2025towardsquantifying,zhang2025adammini,zhao2025deconstructing},
where low-frequency classes are learned slowly by GD~\citep{pmlr-v202-francazi23a,kunstner2024heavytailed}.
We complement these works by proving a separation 
of gradient and sign descent on the cross-entropy loss on imbalanced data.

\textbf{Dynamics under cross-entropy loss.} 
Multi-step trajectories are difficult to obtain 
because the softmax couples the weights.
Existing analyses instead study asymptotic properties such as
the implicit bias toward max-margin solutions
\citep{soudry2018the,pmlr-v80-gunasekar18a,fan2025implicit},
use one-step analyses as a proxy~\citep{cabannes2024learning,kim2026sharp},
study invariants of the dynamics~\citep{varre2026gradient},
design special initializations that decouple the dynamics~\citep{garrod2026diagonalizing},
or reduce them to systems of coupled ODEs 
that can be integrated~\citep{10.1093/imaiai/iaae028,collinswoodfin2025exact}.
Most closely related to our analysis of gradient descent,
\citet{tsiolis2026sgdmulticlass} 
derive a similar asymptotic equivalence for gradient descent on
a Gaussian mixture with many imbalanced components.
Their analysis relies on the uniform confusion among incorrect classes 
to reduce the $d$-dimensional coupled dynamics 
to a solvable two-dimensional system.
We instead show that a closed-form trajectory is available in the
large-$d$ limit under Zipfian data and uniform initialization.
Our model allows nonuniform output-class probabilities and yields
a GD timescale of $t\sim d^2$ instead of the~$t\sim d$
scaling under the mixture model of \citet{tsiolis2026sgdmulticlass}.

\textbf{Scaling laws and heaviness of tails.} 
Power-law source and capacity assumptions are widely used to describe
asymptotic learning behavior~\citep{caponnetto2007optimal}.
Related work derives scaling laws from power-law decay in the spectrum 
and target coefficients \citep[e.g.,][]{berthier2020tight,cui2021generalization,lyu2025solvable,paquette2024phases}.
These analyses typically operate in a power-law regime 
with a large exponent $\alpha>1$. 
Our Zipfian setting has heavier tails, with $\alpha=1$,
which produces dimension-dependent iteration complexity
and might be a more relevant description of 
the behavior observed when changing the vocabulary size~\citep{gowda2020finding,tao2024scaling}.

\textbf{Sign-based optimization.}
Closest to our optimizer comparison, 
\citet{yadav2025provable} use $\ell_\infty$ smoothness to show
better upper bounds for SD over normalized GD 
when fitting a Zipfian unigram problem under regularized KL divergence,
getting scalings of \smash{$\log^2(d)$} and $d$, respectively.
{We instead derive exact asymptotics for GD and SD,
showing a larger separation in the bigram~setting.}

\section{Problem Set-up}
\label{sec:setup}
We start by defining the linear bigram problem 
and describing our strategy for the analysis.
\begin{restatable}[Linear bigram model]{definition}{DefBigramModel}
    \label{def:bigram_model}
We consider a linear bigram model where $\vx_i, \vy_i \in \{0,1\}^d$ 
for~$i \in \{1, \dots, n\}$ are the one-hot encodings of the current and next token, respectively, 
fit by a linear model with weights $\mW \in \R^{d \times d}$
to the cross-entropy loss,
\begin{equation*}
    \Loss(\mW)
    = \frac{1}{n}\sum_{i=1}^{n}\ell(\mW;\vx_i,\vy_i),
    \quad \text{ where } \quad 
    \ell(\mW;\vx,\vy)=\log\parenbigg{
        \sum_{k=1}^{d}\exp\parenbig{\ve_k^\top \mW\vx}
        }
        - \vy^\top\mW\vx,
\end{equation*}
where $\ve_k$ is the $k$-th basis vector.
We consider the population loss ($n \to \infty$)
under the marginal and conditional distributions $\pi_k = p(\vx = \ve_k)$ 
and $\pi_{k | j} = p(\vy=\ve_k \cond \vx=\ve_j)$
for all $j,k \in [d]$, giving
\aligns{
    \Loss(\mW) 
    = - \sum_{j=1}^d \pi_j \sum_{k=1}^d \pi_{k|j} \log\paren{p_{k|j}},  
    \qquad \text{ where } \qquad
    p_{k | j} = \frac{\exp\paren{w_{k,j}}}{\sum_{l=1}^d \exp\paren{w_{l,j}}},
}
where $w_{k,j}$ is the $(k,j)$-th entry of $\mW$.
A solution $\mW^*$ gives predicted probabilities $p_{k|j} = \pi_{k|j}$, as
\begin{equation*}
    \partial_{w_{k,j}}
    \Loss(\mW^*)
    = \pi_j ( p_{k|j} - \pi_{k|j}) = 0.
\end{equation*}
\end{restatable}
We assume the distribution of the data is Zipfian, 
to reflect the frequency of words in natural language~\citep{piantadosi2014}. 
This approximation is discussed and verified empirically by \citet{kunstner2025scaling} 
on OpenWebText~\citep{gokaslan2019openwebtext}.
\begin{restatable}[Zipf assumption]{assumption}{AssumZipf}
    \label{ass:zipf}
    We assume the frequency 
    of words over the vocabulary
    $\pi_1, \ldots, \pi_d$
    and the conditional distribution of the next word $j$
    given the current word $k$, $\pi_{j| k}$, follow Zipf's law,
    \begin{align*}
        \pi_k = \frac{1}{k H_d} \, \text{ for all } k,
        && \text{ and } &&
        \pi_{k|j} = \frac{1}{k H_d} \, \text{ for all } j, k,
        && \text{where } &&
        H_d = \sum_{k=1}^d \frac{1}{k} \sim \log(d).
    \end{align*}
\end{restatable}
In \Cref{ass:zipf}, 
we assume that the conditional distributions are sorted 
and identical for all input words to simplify notation, as $\pi_{k| j} = \pi_k$ for all $j, k$.
This part of the assumption is 
without loss of generality as 
we could allow each conditional distribution to follow Zipf's law 
after a permutation of the indices,
such that each input word has a different most likely output word.
This permutation does not change the dynamics of the loss
under gradient or sign descent.

\textbf{Initialization and relative error.}
Throughout the paper, we assume that the model is initialized 
at the uniform distribution. 
Let $w_{k,j}(t)$ be the iterates of gradient descent after $t$ steps,
producing the predicted probabilities~\smash{$p_{k|j}(t)$}.
We make the choice~\smash{$w_{k,j}(0) = \log(1/d)$}
such that~\smash{$p_{k|j}(0) = \exp(w_{k,j}(0)) = 1/d$} for every $k$,
which simplifies some equations down the line,
but the dynamics are invariant to a constant shift; 
$\mW(0) + c\vone$ leads to the same predicted probabilities for any~$c$.
As the loss at initialization diverges as $d \to \infty$, 
we use the~relative~error~to~measure~progress.
\begin{definition}[Relative error]
    \label{ref:def_error}

    As~$\Loss(\mW(0)) - \Loss^* \sim \frac{1}{2}\log(d)$,
    we define the relative error
    \[ 
    r(\mW(t)) 
    \defeq \frac{\Loss(\mW(t)) - \Loss^*}{\Loss(\mW(0)) - \Loss^*} 
    = 
    \frac{1}{\Loss(\mW(0)) - \Loss^*} 
    \sum_{j=1}^{d}
    \pi_j
    \sum_{k=1}^{d}
    \pi_{k|j}\log\paren{\dfrac{\pi_{k|j}}{p_{k | j}(t)}},
    \]
    which starts at $r(\mW(0)) = 1$ and satisfies $r(\mW^*) = 0$ 
    at the solution.
\end{definition}

\textbf{Plan for the analysis.}
We outline the main ideas used in the analysis of gradient and sign descent.

\textbf{For gradient descent}, 
a closed-form trajectory under cross-entropy loss is impossible in general. 
Our approach is to get an asymptotic result as $d \to \infty$ for Zipf-distributed data.
We show that the error between gradient descent and gradient flow vanishes asymptotically, 
and that the same happens between gradient flow 
and a simplified flow where the softmax is replaced by an exponential. 
This substitution removes the coupling between the weights
and gives a closed-form solution.

\textbf{For sign descent}, 
the weights are constrained to a discrete grid of mesh size $\eta$,
so sign descent cannot converge with a fixed step-size.
We derive a constant step-size for a given budget $T$
that balances errors due to oscillations and under-optimization,
and simplify the analysis by modeling the oscillatory phase as a random process.
We confirm that our predictions match empirical observations.

\section{Dynamics of Gradient Descent}
\label{sec:gd}
 We can now study the GD dynamics, given by the following update for each weight:
\aligns{
    w_{k,j}(t+1) = w_{k,j}(t) - \eta \pi_j \paren*{
        p_{k|j}(t) - \pi_{k|j} 
    }.
}
The dynamics decouple along columns, 
meaning that each $\vw_j$ can be studied independently.

\textbf{Setting the step-size.}
We restrict the analysis to constant step-sizes.
Typical analyses of gradient descent use step-size~$\eta \leq 1/L$ where $L$ 
is the smoothness constant of the loss.
Instead, we choose a step-size below~$2/\lambda_{\max}^*$
where~$\lambda_{\max}^*$ is the largest eigenvalue of the Hessian at the \emph{optimum}.
\begin{restatable}[]{proposition}{PropLargestEigenvalue}
    \label{prop:largest-eigenvalue}
    The largest eigenvalue of the Hessian at the optimum is~\smash{$\lambda_{\max}^* \sim 1/H_d^2 \sim \frac{1}{\log^2(d)}$}.
\end{restatable}
The proof is given in \Cref{apx:gd-gf-basic-step-size}.
This threshold is required for local stability of gradient descent at the optimum,
and allows for a much larger than the one allowed by global smoothness arguments,
as~$L = 1/4\log(d)$.
While arbitrarily large step-sizes on separable logistic regression can 
converge faster through non-monotone dynamics~\citep{pmlr-v247-wu24b},
our problem has a finite optimum, and step-sizes above
the local stability threshold are not guaranteed to be stable~\citep{meng2024gradient}.
{We state our results for \smash{$\eta = H_d^2 \sim 1/\lambda_{\max}^*$}, 
which is within a factor of two of the largest locally stable step-size.
Since the analysis will use a reduction to gradient flow, 
the same result will hold for any smaller step size $\eta' = c \eta$ 
for $c < 1$ by rescaling time by $1/c$.}
We verify numerically that this value is within 
a constant factor of the best step-size by grid search~(see \Cref{fig:gd_eta}, \Cref{apx:gd-gf-basic-step-size}).

\subsection{Continuous Approximation via Gradient Flow}

To simplify the analysis, we consider the following gradient flow 
$\mW^{\mathrm{F}}(t)$ with the update
\begin{equation}
    \dot w^{\mathrm{F}}_{k,j}(t)
    = -\eta \pi_j \parenbigg{
        \frac{e^{w^{\mathrm{F}}_{k,j}(t)}}{Z^{\mathrm{F}}_j(t)} - \pi_{k|j} 
    },
    \qquad \text{ where } \quad 
    Z^{\mathrm{F}}_j(t) = \sum_{k=1}^d e^{w^{\mathrm{F}}_{k,j}(t)}.
\label{eq:gradient_flow_ODE}
\end{equation}
Note that we keep the step-size in the definition of the flow
to have~{$\mW(t) \approx \mW^{\mathrm{F}}(t)$} for $t \in \mathbb{N}$.
We can show that the error between the discrete and continuous dynamics vanishes asymptotically.

\begin{restatable}[Equivalence of discrete and continuous dynamics]{lemma}{ThmFlowApprox}
The difference in relative error between the discrete $\mW(t)$
and continuous $\mW^{\mathrm{F}}(t)$ 
{with step-size $\eta = H_d^2$}
started at a uniform initialization 
vanishes as $d \to \infty$; 
the following bound holds uniformly for all integers $t > 0$:
\begin{equation*}
    |r(\mW(t)) - r(\mW^{\mathrm{F}}(t))| =  O\parenbigg{
        \frac{\log \log d }{\log d} 
    }
    .
\end{equation*}
\label{th:flow_approx}
\end{restatable}
\begin{proof}[Proof sketch]
    The full proof is deferred to \Cref{apx:gd-gf}.
    This result might seem counter-intuitive as the step-size $\eta \sim \log^2(d)$ diverges. 
    The result holds because the 
    frequency of the input word leads to an
    effective step-size for column $j$
    of~{$\eta_j = \eta \pi_j \sim {\log(d)}/{j}$},
    which is small for the vast majority of $j$,
    leading to a negligible discretization error.
    For the frequent words with a large effective step-size,
    we use the fact that Zipf's law is heavy-tailed.
    The majority of the weight of the distribution 
    concentrates in its tail,
    and the error associated with the first \smash{$\floor{\log^2(d)}$} 
    words has a vanishing impact on the total relative error as~$d \to \infty$. 
\end{proof}

\begin{figure}[t]
    \centering
    \vspace{-1em}
    \includegraphics[width=\textwidth]{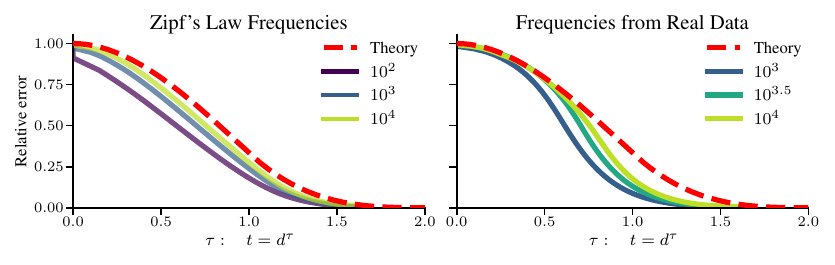}
    \vspace{-2.5em}
    \caption{
        The empirical error converges to our theoretical limit as $d$ increases. 
        Global relative error as a function of the rescaled time $\tau = {\log(t)}/{\log(d)}$ 
        across different dimensions, comparing GD dynamics to our theory 
        on synthetic data~(\textbf{Left}) and real data from the OpenWebText dataset~(\textbf{Right}).
        {While our theoretical prediction does not exactly match real data experiments,
        as the empirical distribution does not exactly match Zipf's law, 
        it still captures the overall trend of the dynamics.}
    }
    \label{fig:limit_synthetic_real}
\end{figure}
With this approximation result,
we can derive an implicit formula for gradient flow.

\newcommand{\medint}{%
  \mathop{\vcenter{\hbox{\scalebox{0.75}{$\displaystyle\int$}}}}%
  \nolimits
}

\begin{restatable}[Exact trajectory of gradient flow]{proposition}{PropExactWSolution}
\label{prop:exact_W_solution}
    Under the gradient flow equation (\ref{eq:gradient_flow_ODE}) 
    with uniform initialization $w^{\mathrm{F}}_{k,j}(0) = -\log(d)$, 
    the exact trajectory is given by:
    \aligns{
        \exp(w^{\mathrm{F}}_{k,j}(t)) = \frac{
            \exp\paren{t \eta \pi_j \pi_{k|j}}
        }{ 
            d + \eta \pi_j \medint_{\!\!0}^t \frac{\exp\paren{s \eta \pi_j \pi_{k|j}}}{Z^{\mathrm{F}}_j(s)} \dif{s} 
        }, 
        \quad \text{where} \quad 
        Z^{\mathrm{F}}_j(s) = \sum_{l=1}^d \exp(w^{\mathrm{F}}_{l,j}(s)).
    }
\end{restatable}
The proof is given in \Cref{apx:gd-gf-basic}.
While this result is implicit, as it depends on $Z^{\mathrm{F}}_j(s)$, 
we can show that \smash{$Z^{\mathrm{F}}_j(s)$} is bounded between $1$ 
and $H_d$~(\Cref{lem:Z_bounds_unified}).
This observation motivates the study of the same trajectory, 
but replacing \smash{$Z^{\mathrm{F}}_j(s)$} with $1$ to decouple the weights,
which effectively corresponds to the dynamics under a decoupled exponential loss.
Those dynamics are of interest because they can be solved explicitly,
while being asymptotically close to the dynamics of gradient flow.

\begin{restatable}[Equivalence of softmax and exponential flow]{lemma}{lemEquivsoftmaxExp}
    \label{lem:equivalence_softmax_exp}
    Let $\mW^{\mathrm{E}}(t)$ denote the weight trajectory governed by 
    $\dot{w}^{\mathrm{E}}_{k,j}(t) 
    = -\eta \pi_j \paren*{\exp(w^{\mathrm{E}}_{k,j}(t)) - \pi_{k|j}}$.
    With the same uniform initialization,
    the difference in relative error between the softmax  
    and exponential flow vanishes with $d$:
    \aligns{
        |r(\mW^{\mathrm{F}}(t)) - r(\mW^{\mathrm{E}}(t))| 
        = O\parenbigg{\frac{\log \log d}{\log d }}.
    }
\end{restatable}
The proof is given in \Cref{apx:gf-ge}.
What remains is to analyze the asymptotic limit 
of the relative error under the exponential flow,
which gives the following result.

\begin{figure}[t]
    \centering
    \vspace{-1em}
    \includegraphics[width=\linewidth]{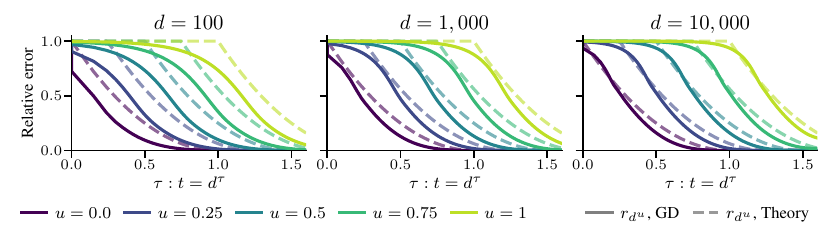}
    \vspace{-2.5em}
    \caption{
        \textbf{Sequential learning of words under gradient descent.}
        Words are learned in waves: 
        the more frequent a word is, 
        the sooner it is learned. 
        Gradient descent dynamics of the per-word relative error 
        for different ratios $u_j$ where $u_j = \log(j) / \log(d)$.
    }
    \label{fig:sequential_wave}
\end{figure}

\begin{restatable}[Asymptotic limit of the relative error]{theorem}{ThmGfLimit}
\label{thm:gf_limit}
    Under the time scaling $t = d^\tau$ with $\tau \in [0, 2)$, 
    the relative error converges as $d \to \infty$ to
    \begin{align*}
        \lim_{d \to \infty} r(\mW(\floor{d^\tau})) &= 2 \iint_{(u,v) \in [0,1]^2 : \tau < u + v} (1 - v) \, \dif{u} \, \dif{v} =
        \begin{cases}
            1 - \tau^2 + \frac{\tau^3}{3} & \text{if } \tau \in [0, 1], \\[2ex]
            \frac{(2 - \tau)^3}{3} & \text{if } \tau \in [1, 2).
        \end{cases}
    \end{align*}
\end{restatable}

\begin{proof}[Proof sketch]
The full proof is deferred to \Cref{apx:ge-limits}.
Replacing~$\mW^{\mathrm{E}}$
in the expression for the relative loss, we have:
\begin{align*}
    r(\mW^{\mathrm{E}}(t)) 
    &\sim \frac{2}{\log(d)} \sum_{j=1}^{d} \sum_{k=1}^{d} \frac{1}{j k H_d^2} 
    \brackets{
        \log(\pi_k) - t\eta\pi_j\pi_{k|j} 
        + \log\paren{
            d + \frac{1}{\pi_{k|j}} \paren{ e^{t\eta\pi_j\pi_{k|j} } - 1 }
        }
    },
    \\
    &= 
    \frac{2}{\log(d)} \sum_{j=1}^{d} \sum_{k=1}^{d} \frac{1}{j k H_d^2} 
    \log \left( 1 - e^{-\frac{t}{jk}} + e^{-\frac{t}{jk}} \frac{d}{kH_d} \right).
\intertext{
    Then, we approximate the sum with a continuous integral~(see \Cref{prop:euler}), yielding
}
    r(\mW^{\mathrm{E}}(t)) 
    &\sim \frac{2}{\log(d)} \int_{1}^{d} \int_{1}^{d} \frac{1}{x y H_d^2} 
    \log \left( 1 - e^{-\frac{t}{xy}} + e^{-\frac{t}{xy}} \frac{d}{yH_d} \right) \dif{x} \,  \dif{y}.
\intertext{
We use the change of variables $x = d^{u}$ and $y=d^v$,
and rescale time by~$t=d^{\tau}$.
As~$\dif{x} = \log(d)d^u \, \dif{u}$ and $\dif{y} = \log(d)d^v \, \dif{v}$,
the resulting $\log^2(d) d^{u+v}$ terms cancel with ${xyH_d^2}$:
}
    r(\mW^{\mathrm{E}}(d^{\tau})) 
    &\sim \frac{2}{\log(d)} \int_{0}^{1} \int_{0}^{1} 
    \log \left( 1 - e^{-d^{\tau - u -v}} + e^{-d^{\tau - u -v}} 
    \frac{d^{1-v}}{H_d} \right) \dif{u} \, \dif{v}.
\end{align*}
Then, two distinct behaviors emerge depending 
on whether $\tau < u+v$ or $\tau > u+v$. 
When~$\tau > u + v$, the integrand goes to $0$, 
meaning that the weights $(j,k)$ have been learned since they produce zero error. 
Conversely, when $\tau < u + v$, the logarithm scales as $(1-v)\log(d)$. 
When multiplied by the global ${2}/{\log(d)}$ prefactor, 
this region contributes $2(1-v)$ to the integral. Thus:
\begin{equation*}
    \lim_{d \to \infty} r(\mW^{\mathrm{E}}(d^\tau)) 
    = 2 \iint_{\tau < u + v} (1 - v) \, \dif{u} \, \dif{v} .
\end{equation*}
The result applies to discrete gradient descent 
on the cross-entropy loss by~\Cref{lem:equivalence_softmax_exp,th:flow_approx}.
\qedhere
\end{proof}

{
In all our results, the error between the asymptotic limit 
and the finite-dimensional dynamics 
is of order $O(\log\log(d)/\log(d))$.
That convergence is slow, and the error 
is still relatively large for values of $d$ that are common in practice.
However, our results indicate reasonable agreement 
between simulation and the asymptotic results 
even for moderate values of $d$~(see e.g. $d=10^4$ in \Cref{fig:limit_synthetic_real}).
This suggests that the asymptotic limit is a good approximation
and that the error is likely smaller than this worst-case bound, 
or that a more refined analysis could yield a tighter bound.
}

\begin{figure}[t]
    \centering
    \vspace{-1em}
    \includegraphics[width=\linewidth]{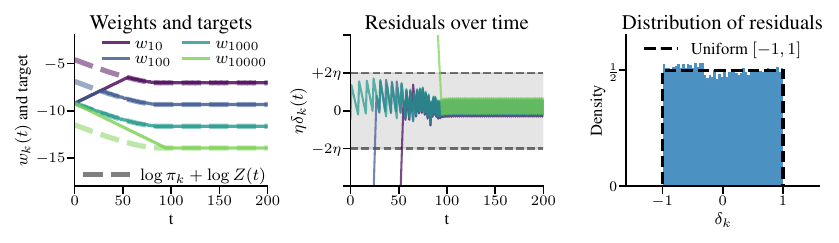}
    \vspace{-2.5em}
    \caption{
        \textbf{Dynamics of sign descent:
        The weights move linearly until they catch their targets.}
        \textbf{Left:} 
        the weights track their associated targets~$\log(\pi_k) + \log(Z^{\mathrm{S}}(t))$
        over time (shown as dashed lines). 
        \textbf{Center:} 
        the residuals $\eta\delta_k$ stay contained within the bound $[-2\eta, 2\eta]$. 
        \textbf{Right:} empirical distribution of~$\delta_k$ 
        over~$k$ at~$t=400$ vs. the uniform assumption.
    }
    \label{fig:weight-dynamics-sign}
\end{figure}

\subsection{Column-by-column Analysis and Sequential Learning}

Since the dynamics of gradient descent decouple along input words/columns,
it is natural to analyze the relative error of a single column.
To study a specific column in the high-dimensional limit, 
we parameterize it by its log-rank, 
that is, we consider a column $j = \floor{d^{u}}$ for $u \in (0,1)$.
\begin{restatable}[Per-context error]{proposition}{PropSequentialLearning}
    \label{prop:sequential-learning}
    Define the relative error for the $j$th input word as
    \aligns{
        r_j(\mW(t)) \defeq \frac{\ell_j(\vw_j(t))-\Loss^*}{\Loss(\mW(0))-\Loss^*},
        \quad \text{ where } \quad 
        \ell_j(\vw) \defeq -\sum_{k=1}^d\pi_{k|j}\log(p_{k|j}),
    }
    noting that $\min_{\vw} \ell_j(\vw) = \Loss^*$
    as all the conditional distributions are the same by~\Cref{ass:zipf}.
    Under the time scaling $t = d^\tau$, 
    the relative error of input word 
    $j = \floor{d^u}$ for $u \in (0,1)$ converges to
    \begin{equation*}
        \lim_{d \to \infty} r_{\floor{d^u}}(\mW(\floor{d^\tau})) = (1 - \max(0, \tau - u))^2 \mathbbm{1}_{\{\tau - u \le 1\}}.
    \end{equation*}
\end{restatable}
The proof, in \Cref{apx:sequential-learning}, reuses the same arguments.
The per-input dynamics show that words are learned sequentially: 
word $j$ is not learned (meaning $r_j(\mW(\floor{d^\tau})) \to 1$)
until time reaches~$\tau = u_j$~(meaning $t = j$) 
and is fully learned at~$\tau = 1 + u_j$~(corresponding to~$t = d \cdot j$),
as illustrated on~\Cref{fig:sequential_wave}. 
Those results are similar to the sequential learning results 
of~\citet{tsiolis2026sgdmulticlass},
but with a larger dimension dependence
due to the imbalance in both the inputs and~outputs.

\section{Dynamics of Sign Descent}
\label{sec:sign}

We now extend our analysis to sign descent,
with iterates  $\mW^\mathrm{S}(t)$,
and predicted probabilities $p_{k|j}^\mathrm{S}$.
\begin{definition}[Sign descent update]
    With $Z^{\mathrm{S}}_j(t)=\sum_k\exp(w^{\mathrm{S}}_{k,j}(t))$, the update rule is given by:
    \begin{equation*}
    \begin{aligned}
        w^{\mathrm{S}}_{k,j}(t+1) 
        &\defeq w^{\mathrm{S}}_{k,j}(t) - \eta \sign\paren{\pi_j \paren{
            p_{k|j}^\mathrm{S}(t)
            - \pi_{k|j}}}, 
        \\
        &\,\,= w^{\mathrm{S}}_{k,j}(t) - \eta \sign\paren{w^{\mathrm{S}}_{k,j}(t) - \log(\pi_{k|j}) - \log Z^{\mathrm{S}}_j(t)}.
    \end{aligned}
    \end{equation*}
\end{definition}
The sign update does not depend on the context $j$ 
as the sign ignores the magnitude of $\pi_j$,
and under our assumption about the conditional distributions,
we have~\smash{$\pi_{k|j} = \pi_{k | j'}$}~(Assumption \ref{ass:zipf}). 
We thus omit the column index $j$ and write $\vw^{\mathrm{S}}(t)$ for an arbitrary column.
The dynamics of sign descent are first linear, as the step is always~$\eta$, 
then oscillate around the target, as illustrated in \Cref{fig:weight-dynamics-sign}.
We can formalize this behavior in the following proposition, 
proved in \Cref{apx:weight-dynamics}.
\begin{restatable}[Weight dynamics]{proposition}{PropWeightDynamics}
    \label{prop:weight-dynamics}
    Let $\log(\pi_k) + \log Z^{\mathrm{S}}(t)$ be the (moving) target of weight~$w^{\mathrm{S}}_{k}(t)$. 
    Under sign descent, $w^{\mathrm{S}}_k$ always increases (or always decreases) 
    until it reaches its target, then oscillates around it.
    That is, if $w^{\mathrm{S}}_k(t) - \log(\pi_k) - \log Z^{\mathrm{S}}(t)$ first changes sign at $T_k$, 
    \begin{align*}
        w^{\mathrm{S}}_k(t) = w^{\mathrm{S}}_k(0) \pm \eta t \, \text{ for } \, t \le T_k, 
        && \text{ and } &&
        \abs{w^{\mathrm{S}}_k(t) - \log(\pi_k) - \log Z^{\mathrm{S}}(t)} \le 2\eta 
        \, \text{ for } \, 
        t \ge T_k.
    \end{align*}
\end{restatable}

\begin{figure}[t]
    \centering
    \vspace{-1em}
    \includegraphics[width=\linewidth]{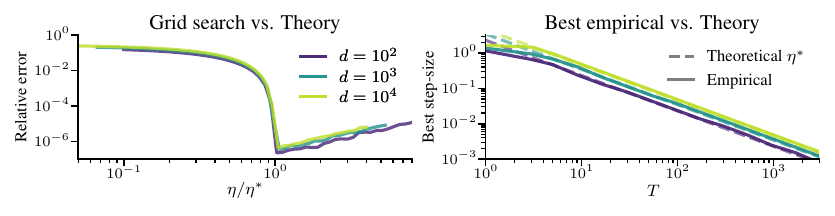}
    \vspace{-2.5em}
    \caption{%
    \textbf{The theoretical step-size~$\eta^* = \log(d) / 2T$ is close to optimal.}
    \textbf{Left:} 
    Relative error vs. step-size~$\eta$ for varying dimensions $d$ at $T=1000$
    shows that $\eta^*$ is close to the empirical minimizer.
    \textbf{Right:} 
    Theoretical $\eta^*$ tracks
    the best step-size by grid-search 
    over a range of budgets and dimensions.
    }
    \label{fig:sign-gridsearch-eta}
\end{figure}

\textbf{Setting the step-size.}
Due to the oscillations, the error cannot vanish
unless the step-size $\eta$ goes to $0$ as $T \to \infty$.
To minimize the error of sign descent after a fixed budget of $T$ steps,
the step-size $\eta$ must be chosen to trade off between two sources of error.
If~$\eta$ is too large, the weights will oscillate 
around their targets with an amplitude proportional to $\eta$, 
leading to a large error.
If~$\eta$ is too small, 
the error will be large because the weights are still far from their targets
after $T$ steps.

Minimizing the error exactly for a finite dimension $d$ 
and budget $T$ is difficult because the dynamics 
of sign descent on the cross-entropy loss are not linear
and are coupled across weights.
As a heuristic, we compute a lower bound on the step-size $\eta$ 
needed to guarantee that the weights reach their targets 
when optimized using a gradient flow approximation of the dynamics.
\begin{restatable}[Minimum step-size for sign flow]{proposition}{PropSignEta}
    \label{prop:sign-eta}
    For sign flow with step-size $\eta$, 
    \aligns{
        \dot \vw(t) = -\eta \sign\parenbig{
            \vw(t) - \log\pi - \log\parenbig{\textstyle\sum_{k=1}^d e^{w_k(t)}}
        },
    }
    the step-size needs to be at least $\eta \geq \log(d)/2T$
    to hit the solution at time $T$.
\end{restatable}
The proof is given in \Cref{apx:sign-step-size}.
While this is only a lower bound for the continuous-time version 
of the algorithm, it appears to be a good approximation 
for the discrete version of the dynamics;
we verify empirically that $\eta^*$ is close to the empirical 
minimizer of the relative error via grid search
in~\Cref{fig:sign-gridsearch-eta}
and conjecture that it is optimal for the large $d$, large $T$ regime.

{\subsection{Simplified model of the oscillations}}

Once the system has entered the oscillatory regime, the weights oscillate around their targets. 
To simplify, we model the oscillatory phase as a random process,
where the residuals are i.i.d. uniform random variables of magnitude $\eta$. 

\begin{restatable}[Uniform residuals]{assumption}{AssUniformResiduals}
\label{assum:uniform_residuals}
We assume that, 
with the step-size $\eta = \log(d)/(2T)$,
all weights have reached the oscillatory regime at time $T$
and satisfy 
\begin{equation*}
    w^{\mathrm{S}}_k(T) = \log \pi_k + c_T + \eta \delta_k, \qquad k = 1,\dots,d,
\end{equation*}
where $c_T$ is a constant common shift and $\delta_1, \dots ,\delta_d$ are i.i.d. with distribution $\mathcal{U}([-1,1])$.
\end{restatable}

{
The main purpose of this assumption is to avoid having to track 
the exact trajectory of the weights, which depends heavily on the initial conditions.
We will use this assumption to derive asymptotic results for sign descent in the next section, 
but we first show that it is indeed a reasonable approximation.
}

\begin{figure}[t]
    \vspace{-1em}
    \includegraphics{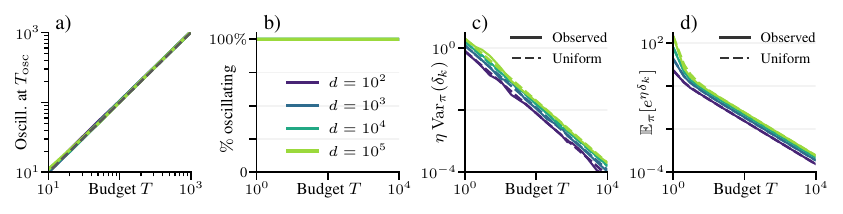}
    \vspace{-2.0em}
    \label{fig:sign-oscillation}
    \caption{{\textbf{Empirical validation of \Cref{assum:uniform_residuals}.}
    Verifying that the iterates reach the oscillatory regime 
    after $\approx T$ steps when using the step-size $\eta = \log(d)/2T$
    derived in \Cref{prop:sign-eta},
    and that the statistics of the residuals~(\ref{eq:uniform_residuals_moments})
    match those under the uniform assumption of \Cref{assum:uniform_residuals}.
    \textbf{a)}
    Time $T_{\mathrm{osc}}$ at which the oscillatory regime starts 
    when using a step-size $\eta = \log(d)/2T$ for different dimensions $d$;
    the oscillatory regime starts very close to $T$ for all $d$.
    \textbf{b)}~Proportion of weights that have reached the oscillatory regime at time $T$ 
    when using the slightly larger step-size $\eta' = 1.05 \eta$.
    \textbf{c, d)}~Empirical weighted variance of the residuals $\delta_k$
    and 
    weighted mean of the exponential of the residuals $\exp(\eta \delta_k)$
    compared to the expected results under the uniform assumption~\cref{assum:uniform_residuals}.
    }}
\end{figure}

{
Empirically, the distribution of the residuals once the system 
has reached the oscillatory regime is close to uniform,
as shown in \Cref{fig:weight-dynamics-sign} (Right).
We technically do not need the independence assumption for the proof, 
and will only use the fact that the uniformity assumption 
gives us control over statistics involving the residuals, such as 
\alignn{
    \sum_{k=1}^d \pi_k \delta_k^2 
    \sim \Var\paren{\delta_k}
    = \frac{1}{3},
    \quad \text{ and } \quad 
    \sum_{k=1}^d \pi_k \exp(\eta \delta_k)
    \sim \mathbb{E}(\exp(\eta \delta_k))
    = \sinh(\eta)
    \label{eq:uniform_residuals_moments}
}
We verify empirically that the iterates reach the oscillatory regime 
after close to $T$ iterations given the step-size $\eta = \log(d)/2T$ in \Cref{fig:sign-oscillation}.
The first panel shows that the start of the oscillation occurs 
very soon after $T$ iteration with the step-size $\eta = \log(d)/2T$,
and the second panel shows that 100\% of the weights have 
reached the oscillatory regime at the end of the budget $T$ 
when using a slightly larger step-size $\eta'$ that is 5\% larger than $\eta = \log(d)/2T$.
Those results indicate that 
even though the step-size was derived heuristically 
from the continuous-time approximation,
sign descent still hits the oscillatory regime 
near the end of the budget $T$ in practice.
To confirm that the distribution 
of the residuals is indeed close to uniform,
we verify that the statistics of the residuals 
match the expected results from the uniform distribution 
given in \Cref{eq:uniform_residuals_moments}.
The results, shown in \Cref{fig:weight-dynamics-sign} (c, d),
indicate that the approximation is reasonable.
}

\subsection{Relative Error Analysis}
{
    Taking \Cref{assum:uniform_residuals}
    as a starting point, 
    we now analyze the relative error of sign descent after $T$ steps.
    We note that the only source of randomness in the result below
    is due to the assumption that the residuals are uniformly distributed.
}
\begin{restatable}[Asymptotic relative error of sign descent]{theorem}{ThmSdGeneral}
\label{thm:sd_general}
Under \Cref{assum:uniform_residuals}, as $d \to \infty$, 
the relative error under 
sign descent with step-size $\eta = \log(d)/(2T)$ satisfies
\[
r(\vw^{\mathrm{S}}(T)) \;=\; \frac{2}{\log(d)}\,\log\parenbigg{\frac{\sinh \eta}{\eta}} \, \parenbig{1 + o_{\mathbb{P}}(1)}.
\]
\end{restatable}

\begin{proof}[Proof sketch]
The full proof is deferred to \Cref{apx:sd_limits}.
We can express the excess loss as~\smash{$
\ell(\vw^{\mathrm{S}}(T)) - \ell^* = -\eta \sum_k \pi_k \delta_k + \log\paren*{\sum_j \pi_j \exp(\eta\delta_j)}
$}.
As the weights $\pi_1, \ldots, \pi_d$ have heavy enough tails
to put mass on the entire distribution, 
a weighted law of large numbers shows that this concentrates around 
$\log(\mathbb{E}[e^{\eta \delta}]) = \log(\sinh(\eta)/\eta)$
for $\delta$ from $\mathcal{U}[-1,1]$. 
Normalizing by the initial loss~$\ell(\vw^{\mathrm{S}}(0)) - \ell^* \sim \log(d)/2$ 
gives the result.
\end{proof}

\begin{restatable}[Different regimes]{corollary}{CorSdBoth}
\label{cor:both}
Depending on the relationship between $T$ and $d$, 
we have the simplified asymptotic equivalences:
\begin{align*}
    &\text{ If $T \ll \log(d)$, } 
    &
    r(\vw^{\mathrm{S}}(T)) 
    &\sim \frac{1}{T} &\text{ in probability}.
    \\
    &\text{ If $T \gg \log(d)$, } 
    &
    r(\vw^{\mathrm{S}}(T)) 
    &\sim  \frac{\log(d)}{12\, T^2} &\text{ in probability}.
\end{align*}
\end{restatable}
\begin{proof}
\textbf{If $T \ll \log(d)$}, then $\eta = \log(d)/(2T) \to \infty$ and
$\log(\sinh \eta/\eta) \sim \eta$,
giving that~{$(2/\log(d))\,\log(\sinh\eta/\eta) \sim 2\eta/\log(d) = 1/T$}.

\textbf{If $T \gg \log(d)$}, then $\eta = \log(d)/(2T) \to 0$, 
and by Taylor expansion $\log(\sinh \eta / \eta) = \eta^2/6 + O(\eta^4)$, 
giving that~$r(\vw^{\mathrm{S}}(T)) = (2/\log(d))\cdot \eta^2/6 \cdot (1 + o_{\mathbb{P}}(1)) 
\sim \log(d)/(12 T^2)$ in probability.
\end{proof}

\begin{figure}[t]
    \centering
    \vspace{-1em}
    \includegraphics[width=\linewidth]{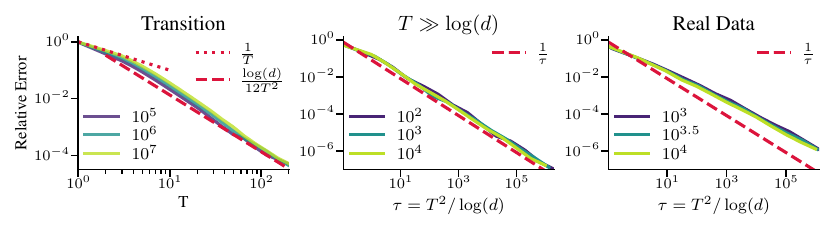}
    \vspace{-2.5em}
    \caption{%
        Empirical results match our theory: 
        the relative error in the oscillatory regime is $\frac{\log(d)}{12T^2}$ 
        for $T$ sufficiently large and ${1}/{T}$ when $T$ is small. 
        Final relative error plotted against the final time for large $d$ 
        using $\eta = \log(d) / 2T$ (\textbf{Left}),
        and using a grid search for the step-size 
        on synthetic data~(\textbf{Center}) and real data~(\textbf{Right}).
    }
    \label{fig:opt_eta_sgd}
\end{figure}

The first regime corresponds to scaling the vocabulary size $d$ 
to infinity while keeping the budget~$T$ fixed or growing more slowly than $\log(d)$. 
However, it is not realistic in practice because $\log(d)$ grows slowly;
even with $d= 10^{10}$, it would only describe a budget of~$T \ll 23$ iterations.
This switch is confirmed experimentally in \Cref{fig:opt_eta_sgd}; 
the $1/T$ behavior is visible only for small $T$ even at $d = 10^7$ 
before the transition to the $\log(d)/(12T^2)$ regime that governs the rest of the dynamics,
explaining the~$1/T^2$ scaling observed empirically by \citet{kunstner2025scaling}.

\section{Conclusion}
We presented scaling laws for GD and SD as the vocabulary size grows 
under the cross-entropy loss. 
To do so, we showed that under a power law with exponent $1$, 
the dynamics of GD are asymptotically equivalent 
to a continuous-time flow with a simpler exponential loss that decouples the weights, 
leading to the same behavior asymptotically.
The analysis of the linear bigram model
shows that the sign normalization mitigates the difficulty encountered by gradient descent.
In particular, sign descent depends only weakly on the dimension in the asymptotic limit, 
and not at all in the $T \ll \log(d)$ regime, which is surprising 
given the behavior of gradient descent.
In the more realistic regime where $\eta = {\log(d)}/{2T}$ is small, 
the number of iterations scales as \smash{$\sqrt{\log(d) / \varepsilon}$}, 
which remains almost independent of the dimension as $\log(d)$ grows slowly with $d$. 
Our analysis shows that the gap between gradient and sign descent
is much larger for the cross-entropy loss than for the MSE loss.

However, our approach has limitations. 
We only treat gradient and sign descent 
in the deterministic setting for simplicity. 
An interesting direction is to combine our gradient-flow analysis,
which handles the coupling induced by the cross-entropy loss,
with tools for analyzing stochastic gradient descent and gradient flow
\citep{kim2026scaling,xiao2025exact,bian2026stochastic}.
{However, this approach is likely to show that sign descent 
looses its advantage over gradient descent in the stochastic setting, 
as the benefits of sign descent and Adam-like methods 
have been documented to be primarily 
in the large-batch/deterministic regime~\citep{kunstner2023noise,marek2025small,sreckovic2025is}.
Studying the impact of momentum would also be interesting;
given that momentum typically accelerates convergence 
from the condition number $\kappa$ to $\sqrt{\kappa}$,
we expect that it could improve the dimension 
dependence of gradient descent from $d^2$ to $d$.
We show empirical evidence for a better dimension-dependent scaling in \Cref{apx:momentum}.}
Finally, the linear bigram model is deliberately simple.
It remains unclear how imbalances in the inputs and outputs interact with depth
in more complex models, and whether limited capacity---such as network width
that grows more slowly than the vocabulary size, as is common in practice---%
changes the scaling behavior of optimizers.

\subsection*{Acknowledgements}

This work has received support from the French government, 
managed by the National Research Agency, 
under the France 2030 program with the reference ``PR[AI]RIE-PSAI''~(ANR-23-IACL-0008). 
Frederik Kunstner is supported by a Marie Sk\l{}odowska-Curie Fellowship 
from the European Union's Horizon Europe Research 
and Innovation program under Grant Agreement No.~101210427.

\subsection*{AI use statement}

In this work, we used generative AI tools to: 
provide a few ingredients for proving mathematical claims, 
assist in the writing of proofs, 
assist with translation, 
and implement methods in code.

We have not used generative AI tools to: 
generate synthetic datasets, 
help develop theoretical models or conceptual frameworks, 
formulate mathematical claims, 
propose or refine hypotheses, 
design or provide feedback on research methodology or experiments, 
clean and reformat datasets, 
support qualitative and thematic data analysis or interpret results.

Additionally, we used generative AI tools to: 
create or modify scientific figures, 
create or edit software code, 
refine and polish the text for the final paper 
and review the final paper to check for mistakes. 

We have reviewed all AI-assisted work. 
Both the code and the mathematical proofs were reviewed by their direct author and checked by a co-author.
We take responsibility for the final content of this work, including text, claims, 
or artifacts produced with the aid of generative AI.

\printbibliography

\newpage
\appendix

\crefalias{section}{appendix}
\crefalias{subsection}{subappendix}
\crefalias{subsubsection}{subsubappendix}

\part{Appendix}\parttoc %

\section{Experimental details}

\textbf{Synthetic data experiments}
run gradient and sign descent on the expected loss, 
using the distribution~$\pi_k \propto 1/k$ and~$\pi_{k|j} \propto 1/(k)$ 
described in \Cref{ass:zipf}.
The weights $\mW$ are initialized at~$\log(1/d)$, 
but any constant initialization would yield the same results.

\textbf{Experiments using real data}
follow the protocol of~\citet{kunstner2025scaling}
on the OpenWebText~\citep{gokaslan2019openwebtext} dataset,
tokenized with BPE~\citep{senrich2016bpe} and a vocabulary of size $d$.
The token and bigram frequencies are then computed over the dataset, 
and used to define the empirical distributions $\pi_k$ and $\pi_{k|j}$.

\textbf{Optimizers and hyperparameters.}
We use plain gradient and sign descent. 
We run Adam in \Cref{fig:optim_quad_vs_ce} without momentum, $\beta_1 = 0$, 
and other parameters set to default values ($\beta_2 = 0.999$, $\varepsilon = 10^{-8}$, no weight decay).
The step-size used is set to its theoretical value for the analysis,
$\eta = H_d^2$ for gradient descent and $\eta = \log(d)/2T$ for sign descent,
or set by logarithmically spaced grid 
with at most a factor of two between consecutive step-sizes.
The grid search is run separately for every dimension $d$ for gradient descent, 
and for every budget $T$ and dimension $d$ for sign descent.
\begin{itemize}[leftmargin=1em]
    \item \Cref{fig:optim_quad_vs_ce,fig:gd_eta,fig:sign-gridsearch-eta} use a grid search.
    \Cref{fig:limit_synthetic_real,fig:sequential_wave} use the theoretically motivated step-size.
    \item \Cref{fig:opt_eta_sgd} uses the theoretical step-size for the left panel, and a grid search for the other panels.
    \item \Cref{fig:weight-dynamics-sign} uses an arbitrary step-size of $\eta = 0.05$.
\end{itemize}

{\textbf{Normalization.}
The plots show the normalized loss, 
$\Loss_d(\mW(t)) - \Loss_d^* / (\Loss_d(\mW(0)) - \Loss_d^*)$.
When plotting results from experiments, 
we use the empirical loss and the empirical optimality gap at initialization 
to normalize the loss.
The theoretical results show the expressions for the 
asymptotic value of the normalized loss in their respective 
theorems and propositions.
}

\textbf{Horizon vs. runtime.}
For gradient descent, our theoretical 
results use a constant step-size 
independent of the horizon
in \Cref{fig:limit_synthetic_real,fig:sequential_wave,fig:gd_eta}.
For sign descent, however, 
the step-size depends on the horizon $T$.
To show the scaling law 
we need to show the loss as a function of the horizon $T$.
The results of \Cref{fig:optim_quad_vs_ce,fig:opt_eta_sgd}
therefore do not show the result of a single run over time, 
but the lower envelope of what is achievable in~$T$ steps of sign descent.
In \Cref{fig:optim_quad_vs_ce}, 
gradient descent shows a run for a single step-size 
while sign descent and Adam use a separate grid search for each horizon $T$
and we show the best result for each $T$.

\textbf{Oscillations.}
Even with an exact grid search, 
the performance of sign descent 
can depend a lot on the exact time at which it is stopped.
We observe period-2 oscillations 
where the loss at even steps is higher 
than the loss at odd steps.
This effect is more pronounced for small $T$;
the period-2 oscillations appear to be on the order of $1/T$.
To smooth this effect in \Cref{fig:optim_quad_vs_ce},
we show the average of the loss over two steps for all algorithms.

\begin{figure}[h]
    \centering
    \includegraphics[width=0.6\textwidth]{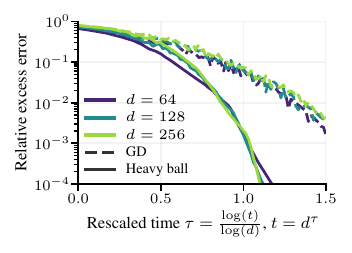}
    {
    \caption{\textbf{Gradient descent with heavy ball momentum improves dimension dependence.}
    Gradient descent with and without heavy-ball momentum, 
    run with a grid search to set the step-size $\eta$ 
    and the momentum parameters $\beta$.
    Heavy-ball appears to scale better with dimension, 
    in that it achieves better performance 
    under the same time rescaling $t = d^\tau$.}}
    \label{fig:apx-momentum}
\end{figure}

{
\subsection{Additional results on heavy ball}}
\label{apx:momentum}
{
    In the main text, we mentioned that momentum 
could potentially improve the scaling with dimension of gradient descent.
We present experimental evidence in \Cref{fig:apx-momentum}
that heavy-ball momentum improves the scaling with dimension of gradient descent
when tuning the parameters via grid-search.}

\input{appendix-gd-new}

\section{Dynamics of Sign Descent}
\label{apx:sign}

This section proves the results of \Cref{sec:sign}
for the dynamics of sign descent.
\begin{description}[leftmargin=0.0em]
    \item[\Cref{apx:weight-dynamics}] 
    proves that the weights oscillate around their targets~(\Cref{prop:weight-dynamics}).
    \item[\Cref{apx:sign-step-size}] proves the lower-bound 
    on the step-size in continuous time~(\Cref{prop:sign-eta}).
    \item[\Cref{apx:sd_limits}] proves 
    the limit for sign descent~(\Cref{thm:sd_general}).
\end{description}

\subsection{The oscillatory phase}
\label{apx:weight-dynamics}

We first show that when the weights reach their targets, 
they oscillate around it by at most $2\eta$.
\Needspace{12\baselineskip}
\PropWeightDynamics*
\begin{proof}[Proof of \Cref{prop:weight-dynamics}]
    As long as the weights are below~(resp. above) their target, 
    they increase~(resp. decrease) by $\eta$ at each step 
    by definition of the sign update.
    What we need to show is that if the update on $w^{\mathrm{S}}_k$ crosses the target, 
    it does not overshoot by more than $2\eta$.
    This happens because the weights change by $\eta$ at each step, 
    and the target can move by at most $\eta$,
    as 
    \begin{align*}
        \log Z^{\mathrm{S}}(t+1) = \log \sum_{k=1}^d e^{w^{\mathrm{S}}_k(t+1)}
        = \log \sum_{k=1}^d e^{w^{\mathrm{S}}_k(t) \pm \eta}
        \in
        [\log Z^{\mathrm{S}}(t) - \eta, \log Z^{\mathrm{S}}(t) + \eta].
    \end{align*}
    The same argument shows that once a weight is within \(2\eta\) of its target, 
    it remains there.
\end{proof}

\subsection{Picking the step-size}
\label{apx:sign-step-size}

To pick the step-size for sign descent, 
we need $\eta$ to be large enough 
so that every weight reaches the oscillatory regime, 
but as small as possible to limit the error due to the oscillations.
To estimate the required scaling between $\eta$, $T$ and $\log(d)$, 
we use continuous sign descent as an approximation
and derive a lower bound on $\eta$ required 
so that each weight reaches its target after time $T$.
We confirm that this step-size generalizes 
to the discrete case experimentally in the main text~(\Cref{fig:sign-gridsearch-eta}).

\PropSignEta*
\begin{proof}[Proof of \cref{prop:sign-eta}]
Equivalently, we want to show that the time to hit a solution is at least~{$T \geq \log(d)/2\eta$}.
The set of possible solutions is
\aligns{
    \setW^* = \{\vw \in \R^d: \vw = \log\pi + c\mathbf 1 : c\in\mathbb R\}. 
}
Since $|\dot w_k|\le\eta$, $\norm{\vw(t) - \vw(0)}_\infty \leq \eta t$.
Hitting the solution set at time $T$ requires
\aligns{
    \eta T 
    \geq \norm{\vw(T) - \vw(0)}_\infty
    \geq 
    \min_{\vw \in \setW^*} \|\vw - \vw(0)\|_\infty
    = 
    \min_{c\in\mathbb R}\,\|\log\pi + c\mathbf 1 - \vw(0)\|_\infty .
}
The solution in $c$ is the negative 
midpoint of the largest and smallest entries of $\log\pi - \vw(0)$,
giving 
\aligns{
    c^* &= -\frac{1}{2}\paren*{
        \max_i\braces{\log\pi_i - \vw_i(0)}
        + \min_i\braces{\log\pi_i - \vw_i(0)}
    },
    \\
    \text{ and } 
    \eta T &\geq 
    \min_{c\in\mathbb R}\,\|\log\pi + c\mathbf 1 - \vw(0)\|_\infty,
    \\
    &= 
    \frac{1}{2}\paren*{\max_i\braces{\log\pi_i - \vw_i(0)} - \min_i\braces{\log\pi_i - \vw_i(0)}},
    \\ 
    &= 
    \frac{1}{2}\paren*{\max_i \log\paren{\frac{1}{iH_d}} - \min_i \log\paren{\frac{1}{iH_d}}}
    = 
    \frac{1}{2}\log(d).
    \tag*{\qedhere}
}
\end{proof}

\subsection{Limit theorems}
\label{apx:sd_limits}

We now move to proving the limit theorems for sign descent, 
which rely on the assumption that the weights have reached the oscillatory regime
and that the residuals are i.i.d. uniform random variables of magnitude at most $\eta$.
We restate here \Cref{assum:uniform_residuals} for convenience.
\AssUniformResiduals*

We can now prove \Cref{thm:sd_general} on the asymptotic relative error of sign descent.
\ThmSdGeneral*
\begin{proof}[Proof of \Cref{thm:sd_general}]
The step-size $\eta = \log(d)/(2T)$ is a function of both $T$ and $d$.
While the asymptotic regime takes $d \to \infty$, 
it does not specify how $T$ scales with $d$. 
We will need to distinguish two regimes separately;
either $T \gg \log(d)$, in which case $\eta \to 0$,
or $T = O(\log d)$, 
in which case $\eta$ diverges, or at least remains bounded below.

\textbf{Small $T$ regime: $\eta \geq \eta_0 > 0$,}
where $\eta_0$ is independent of $d$.
We write the optimality~gap~as 
\aligns{
    \ell(\vw^{\mathrm{S}}(T)) - \ell^*
    &= \log\parenbigg{\sum_{k=1}^d \exp(w^{\mathrm{S}}_k(T))}
    - \sum_{k=1}^d \pi_k w^{\mathrm{S}}_k(T) + \sum_{k=1}^d \pi_k \log \pi_k
    \\
    &=
    \log\parenbigg{
        \underbrace{\sum_{k=1}^d \pi_k \exp(\eta \delta_k)}_{\defeq B_d}
    }
    - \underbrace{\eta \sum_{k=1}^d \pi_k \delta_k}_{\defeq A_d}.
}
The terms $A_d$ and $B_d$ are weighted averages of i.i.d. random variables,
with the following moments,
\begin{subequations}
\aligns{
    \mathbb{E}[A_d] &= 0, 
    &
    \Var(A_d) &%
    \sim \eta^2\frac{\pi^2 }{18 H_d^2} \sim \frac{\pi^2}{72T^2}, 
    \\
    \mathbb{E}[B_d] &= \frac{\sinh \eta}{\eta},
    &
    \Var(B_d) &\sim
    \parenbigg{
        \frac{\sinh(2\eta)}{2\eta} - 
        \frac{\sinh^2(\eta)}{\eta^2}
    }
    \frac{\pi^2}{6 H_d^2}.
}
\end{subequations}
We will show that $B_d$ concentrates around its mean
while $A_d$ is much smaller, giving
\aligns{
    \frac{A_d}{\log(\sinh\eta/\eta)} \inprob 0,
    \quad \text{ and } \quad 
    \frac{\log(B_d)}{\log(\sinh\eta/\eta)} \inprob 1,
    \quad \text{ so that } \quad
    \frac{\ell(\vw^{\mathrm{S}}(T)) - \ell^*}{\log(\sinh\eta/\eta)}  \inprob 1,
}
giving $\ell(\vw^{\mathrm{S}}(T))-\ell^* = \log(\sinh\eta/\eta) \cdot (1 + o_{\mathbb{P}}(1))$.
For $A_d$, using Chebyshev with~$\varepsilon > 0$ gives
\aligns{
    \mathbb{P}\!\left(\left|\frac{A_d}{\log(\sinh\eta/\eta)}\right| > \varepsilon\right) 
    \leq \frac{\Var(A_d)}{\varepsilon^2 \log^2(\sinh\eta/\eta)} 
    = O\!\left(\frac{\eta^2}{\varepsilon^2 H_d^2 \log^2(\sinh\eta/\eta)}\right)
    = O\!\left(\frac{1}{H_d^2}\right),
}
where the last bound uses that either
$\eta$ is bounded as $d \to \infty$ and can be dropped,
or that~$\log(\sinh(\eta)/\eta)^2 \sim \eta^2$, 
which cancels the $\eta^2$ in the numerator,
and~$|A_d/\log(\sinh\eta/\eta)|$ converges to 0 in probability
as~$d \to \infty$.
For $B_d$, we have that 
\aligns{
    \frac{\Var(B_d)}{\mathbb{E}[B_d]^2} 
    = \left[\frac{\sinh(2\eta)/2\eta}{(\sinh\eta/\eta)^2} - 1\right] \sum_k \pi_k^2.
}
Similarly, if $\eta$ is bounded,
the term in brackets is bounded,
or,~$\sinh(2\eta)/(2\eta) \sim e^{2\eta}/(4\eta)$ 
and~$(\sinh\eta/\eta)^2 \sim e^{2\eta}/(4\eta^2)$
as $\eta \to \infty$.
In either case, the term in brackets is $O(\eta)$,
giving
\aligns{
    \frac{\Var(B_d)}{\mathbb{E}[B_d]^2} 
    = O\paren{\frac{\eta}{H_d^2}} 
    = O\paren{\frac{1}{T \log(d)}} \to 0.
}
As the variance vanishes relative to the mean, 
by Chebyshev's inequality, we have that
\aligns{
    \mathbb{P}\!\left(
        \abs{B_d - \mathbb{E}[B_d]} > \varepsilon \mathbb{E}[B_d]\right) 
    \leq 
    \frac{\Var(B_d)}{\varepsilon^2 \mathbb{E}[B_d]^2} \to 0 
    \quad \text{ and } \quad 
    \frac{B_d}{\mathbb{E}[B_d]} 
    =
    \frac{B_d}{\sinh \eta/\eta} \inprob 1,
}
which in turn gives that $\log(B_d)/\log(\sinh\eta/\eta) \inprob 1$.

\textbf{Large $T$ regime: $\eta \to 0$.}
For this regime, we can no longer use the same concentration arguments, 
but can instead use a Taylor expansion in $\eta$ as it is small. 
Using that $e^x = 1 + x + x^2/2 + O(x^3)$, 
\aligns{
    \log\parenbigg{
        \sum_{k=1}^d \pi_k \exp(\eta \delta_k)
    }
    &= 
    \log\parenbigg{
        \sum_{k=1}^d \pi_k (1 + \eta \delta_k + \frac{1}{2}\eta^2 \delta_k^2 + O(\eta^3))
    },
    \\
    &=
    \log\parenbigg{
        1 + \eta \sum_{k=1}^d \pi_k \delta_k + \frac{1}{2} \eta^2 \sum_{k=1}^d \pi_k \delta_k^2 + O(\eta^3)
    }.
    \intertext{Using that $\log(1 + x) = x - x^2/2 + O(x^3)$, we have}
    &=
    \eta \sum_{k=1}^d \pi_k \delta_k + \frac{1}{2} \eta^2 \sum_{k=1}^d \pi_k \delta_k^2 -
    \frac{1}{2}\eta^2 \paren{\sum_{k=1}^d \pi_k \delta_k}^2 + O(\eta^3),
    \intertext{where we gathered the terms in $\eta^3$ and higher into the $O(\eta^3)$ term,
    giving the excess loss as }
    \ell(\vw^{\mathrm{S}}(T)) - \ell^*
    &=
    \frac{1}{2} \eta^2 \sum_{k=1}^d \pi_k \delta_k^2 -
    \frac{1}{2}\eta^2 \paren{\sum_{k=1}^d \pi_k \delta_k}^2 + O(\eta^3),
    \\
    \text{ equivalently, }\quad 
    2\frac{\ell(\vw^{\mathrm{S}}(T)) - \ell^*}{\eta^2}
    &= 
    \sum_{k=1}^d \pi_k \delta_k^2 -
    \paren{\sum_{k=1}^d \pi_k \delta_k}^2 + O(\eta).
}
Using the fact that $\pi_k$ is sufficiently uniform, 
the variance of the sums is $O(\sum_k \pi_k^2)=O(H_d^{-2})$,
and therefore the sums converge in probability to their means of 0 and $1/3$, respectively, 
by Chebyshev's inequality,
$\sum\!{}_{k=1}^d \pi_k\delta_k \inprob 0$,
$\sum\!{}_{k=1}^d \pi_k\delta_k^2 \inprob  \frac{1}{3}$.
This gives the result that 
\aligns{
    \ell(\vw^{\mathrm{S}}(T)) - \ell^* \sim \frac{\eta^2}{6}
    \sim \log\parenbigg{\frac{\sinh\eta}{\eta}}.
}
The first equivalence holds in probability; 
the second follows 
from~$\log(\sinh\eta/\eta) \sim \eta^2/6$ as $\eta \to 0$.

\textbf{Conclusion.} In both regimes, 
$\ell - \ell^* = \log(\sinh\eta/\eta)(1 + o_{\mathbb{P}}(1))$. 
The final result is obtained by dividing by the normalization
factor $\ell(\vw^{\mathrm{S}}(0)) - \ell^* \sim \log(d)/2$.
\end{proof}

\end{document}

%% file: math_commands.tex
\usepackage{amsmath,amsfonts,bm}
\usepackage{bbm}
\usepackage{layouts}
\usepackage{tcolorbox}
\usepackage{printlen}
\usepackage{amsthm}
\uselengthunit{in} 
\usepackage{booktabs}

\usepackage{capt-of}

\newtheorem{theorem}{Theorem}[section]

\usepackage{aliascnt}
\newcommand{\newsharedtheorem}[2]{%
  \newaliascnt{#1}{theorem}%
  \newtheorem{#1}[#1]{#2}%
  \aliascntresetthe{#1}%
}
\newsharedtheorem{corollary}{Corollary}
\newsharedtheorem{lemma}{Lemma}
\newsharedtheorem{proposition}{Proposition}
\newsharedtheorem{assumption}{Assumption}
\newsharedtheorem{question}{Question}
\newsharedtheorem{observation}{Observation}
\newsharedtheorem{definition}{Definition}
\newsharedtheorem{problem}{Problem}
\newsharedtheorem{claim}{Claim}

\def\eqref#1{equation~\ref{#1}}

\def\floor#1{\lfloor #1 \rfloor}
\def\1{\bm{1}}

\def\vone{{\bm{1}}}

\def\ve{{\bm{e}}}

\def\vp{{\bm{p}}}

\def\vu{{\bm{u}}}

\def\vw{{\bm{w}}}
\def\vx{{\bm{x}}}
\def\vy{{\bm{y}}}

\def\mB{{\bm{B}}}

\def\mJ{{\bm{J}}}

\def\mW{{\bm{W}}}

\DeclareMathAlphabet{\mathsfit}{\encodingdefault}{\sfdefault}{m}{sl}
\SetMathAlphabet{\mathsfit}{bold}{\encodingdefault}{\sfdefault}{bx}{n}

\newcommand{\E}{\mathbb{E}}

\newcommand{\R}{\mathbb{R}}

\newcommand{\softmax}{\mathrm{softmax}}

\newcommand{\Var}{\mathrm{Var}}

\DeclareMathOperator*{\argmax}{arg\,max}

\DeclareMathOperator{\sign}{sign}

%% file: appendix-gd-new.tex
\section{Notation}

We summarize the notation used in the paper here for convenience.

\textbf{Matrix notation.}
We use boldface capital letters for matrices, e.g. $\mW \in \R^{d \times d}$,
boldface lowercase letters for vectors, e.g. $\vw \in \R^d$,
and plain lowercase letters for scalars, e.g. $w \in \R$.
The $j$-th column of a matrix $\mW$ is denoted by~$\vw_j = \mW[:,j]$,
the $(k, j)$-th entry is denoted by~$w_{k, j}=\mW[k, j]$. 
In multiple cases in the appendix, 
we drop the column index $j$ for readability. Under \Cref{ass:zipf}, all columns have the same target distribution, although their GD and gradient-flow time scales depend on $j$.
The same superscripts apply to vectors and scalar entries. For example, we write~$\vw = \vw_j$ and~$w_k = \mW[k, j]$ for a fixed column $j$.

\textbf{Derivatives.}
We use $\nabla$ to denote the gradient of a function, 
$\partial_x f(x)$ to denote the partial derivative with respect to $x$,
and a dot to denote time derivative in the context of gradient flow, e.g.~$\dot w_{k, j}(t)$.

\textbf{Different algorithms.}
As we have to describe the dynamics of multiple algorithms, 
we use the following superscripts to distinguish them:
\aligns{
    &\text{Gradient descent:}
    && \mW(t), \quad t = 0, 1, \ldots, T,
    & Z_j(t) &= \textstyle Z(\vw_j(t)),
    & p_{k|j}(t) = p_k(\vw_j(t)),
    \\
    &\text{Gradient flow:}
    && \mW^{\mathrm{F}}(t), \quad t \ge 0,
    & Z^{\mathrm{F}}_j(t) &= Z(\vw_j^\mathrm{F}(t)),
    & p_{k|j}^\mathrm{F}(t) = p_k(\vw_j^\mathrm{F}(t)),
    \\
    &\text{Exponential flow:}
    && \mW^{\mathrm{E}}(t), \quad t \ge 0,
    & Z^{\mathrm{E}}_j(t) &= Z(\vw_j^\mathrm{E}(t)),
    \\
    &\text{Sign descent:}
    && \mW^{\mathrm{S}}(t), \quad t = 0, 1, \ldots, T,
    & Z^{\mathrm{S}}_j(t) &= Z(\vw_j^\mathrm{S}(t)),
    & p_{k|j}^\mathrm{S}(t) = p_k(\vw_j^\mathrm{S}(t)),
}
where $Z$ and $p_k$ refer to the generic functions
\aligns{
    Z(\vw) = \sum_{j=1}^d \exp(w_j),
    && \text{ and } &&
    p_k(\vw) = \frac{\exp(w_k)}{Z(\vw)}.
}

\textbf{Asymptotic notation.}
We use $O(\cdot)$ for the standard big-O notation, 
$\inprob$ for convergence in probability
and $o_p(1)$ to denote a term that vanishes in probability as $d \to \infty$.
We use $\sim$ for asymptotic equivalence, e.g. $f(d) \sim g(d)$ means~$\lim_{d \to \infty} f(d)/g(d) = 1$.

\textbf{Special functions.}
The term $H_d$ denotes the $d$-th harmonic number, $H_d = \sum_{k=1}^d 1/k \sim \log(d)$.
The term $\sinh(x)$ denotes the hyperbolic sine of $x$, defined as $\sinh(x) = (e^x - e^{-x})/2$.

\section{Gradient descent}
This section gives a detailed proof of the asymptotic result in \Cref{thm:gf_limit}
and the details of the reduction 
from gradient descent to gradient flow~(\Cref{th:flow_approx})
to exponential flow~(\Cref{lem:equivalence_softmax_exp}).

\begin{description}[leftmargin=0.0em]
    \item[\Cref{apx:gd-gf-basic}] expands on the problem setup of \Cref{sec:setup},
    describes the scaling of the step-size for gradient descent~(\Cref{prop:largest-eigenvalue}),
    and derives preliminary results used in the rest of the appendix.
    \item[\Cref{apx:gd-gf}] 
    proves \Cref{th:flow_approx},
    the equivalence between gradient descent and gradient flow, 
    up to a technical result on the gradient flow dynamics left to the next section.
    \item[\Cref{apx:gf-properties}] fills in these details 
    by analyzing the dynamics of gradient flow.
    \item[\Cref{apx:gf-ge}] proves 
    \Cref{lem:equivalence_softmax_exp},
    the equivalence between gradient flow and exponential flow.
    \item[\Cref{apx:ge-limits}] proves \Cref{thm:gf_limit} 
    by giving the asymptotic limits of the exponential flow.
    \item[\Cref{apx:sequential-learning}]
    proves \Cref{prop:sequential-learning} 
    about sequential learning of the context words.
\end{description}

\subsection{Basic results and setting the step-size}
\label{apx:gd-gf-basic}
This section gives more information about the 
description of the problem setup in \Cref{sec:setup,sec:gd}
and derives basic results about the dynamics of gradient descent and gradient flow
that are used in the rest of the appendix.
\begin{description}[leftmargin=0em]
    \item[\Cref{apx:gd-gf-basic-setup}]
    derives the population loss in \Cref{def:bigram_model} and
    the scaling of the initial error with the dimension $d$ in \cref{ref:def_error}.
    \item[\Cref{apx:gd-gf-basic-step-size}]
    proves~\Cref{prop:largest-eigenvalue},
    showing that the largest eigenvalue of the Hessian at the optimum scales as $1/\log(d)^2$,
    which we use to set the step-size for gradient descent to~{$\eta = H_d^2\sim\log(d)^2$}.
    \item[\Cref{apx:gd-gf-preliminary}]
    proves \Cref{prop:exact_W_solution}
    and derives results about the dynamics of the normalizer 
    that are used in the rest of the appendix.
\end{description}

\subsubsection{Problem setup}
\label{apx:gd-gf-basic-setup}

We start with the derivation of the population loss and its gradient under \Cref{ass:zipf}.
\DefBigramModel*
\begin{proof}[Proof of derivations in \Cref{def:bigram_model}]
    If $\vx$ is the one-hot encoding of $j$ 
    and $\vy$ the one-hot encoding of~$k$, 
    then~{$\vy^\top \mW \vx = w_{k, j}$}, 
    so the loss for a sample reduces to~{$\ell(\mW; j, k) = - \log(p_{k|j})$}.
    Expanding the expectation over the joint distribution gives the loss. 
    Differentiating w.r.t.~$w_{k, j}$ gives:
    \[
    \partial_{w_{k, j}}
    \Loss(\mW)
    = - \pi_j \! \sum_{k'=1}^d \pi_{k'|j} \paren{ \mathbf{1}_{k'=k} - p_{k|j}} 
    = \pi_j \paren{ p_{k|j} - \pi_{k|j} }. 
    \qedhere
    \]
\end{proof}
We give the scaling of the initial error with the dimension $d$ discussed in \Cref{ref:def_error}.
\begin{claim}
\label{claim:initial_error}
    The initial error scales as $d \to \infty$: $\Loss(0) - \Loss^* \sim \frac{1}{2}\log(d)$.
\end{claim}
\begin{proof}
At initialization, the softmax is uniform, i.e. $p_{k|j} = 1/d$. Therefore,
\begin{align*}
\Loss(0) - \Loss^*
&= \sum_{j=1}^d \pi_j \sum_{k=1}^d \pi_{k|j} \log\!\left(\frac{\pi_{k|j}}{1/d}\right) 
= \log(d) + \sum_{j} \pi_j \sum_{k} \pi_{k|j} \log(\pi_{k|j}),\\
&= \log(d)  -\log(H_d) \sum_{k=1}^d \frac{1}{k H_d}
 - \frac{1}{H_d} \sum_{k=1}^d \frac{\log(k)}{k}.
\end{align*}
Using
$H_d \sim \log(d)$ and
$\sum_{k=1}^d \frac{\log(k)}{k} \sim \frac{1}{2}\log^2(d)$,
we obtain
$\Loss(0) - \Loss^* \sim \frac{1}{2}\log(d)$.
\qedhere
\end{proof}

\subsubsection{Step-size scaling for gradient descent}
\label{apx:gd-gf-basic-step-size}

\begin{figure}[t]
    \centering
    \includegraphics[]{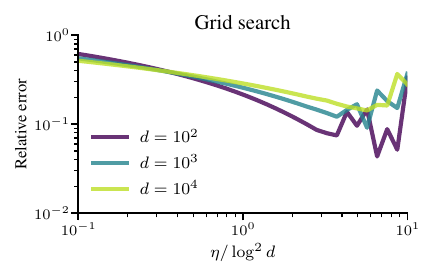}
    \caption{The best step-size is within a constant factor of our choice of $\eta = H_d^2 \sim \log(d)^2$.
    Final relative error $r(T)$ as a function of the scaled step-size $\eta / \log^2(d)$, evaluated at $T=d$.}
    \label{fig:gd_eta}
\end{figure}

We now move on to the scaling of the step-size for gradient descent.
We set the step-size $\eta$ to be inversely proportional 
to the maximum eigenvalue of the Hessian at the optimum $\lambda_{\max}^*$.
This value is a natural candidate as~$\eta=2/\lambda_{\max}^*$ is the threshold at which 
the linearized update reaches the boundary of local stability at the minimum.
While it is difficult to establish the optimality of the step-size,
we provide empirical evidence that~$\eta = 1/\lambda_{\max}^*$ 
is within a constant factor of the optimal step-size in \Cref{fig:gd_eta}
for the range of dimensions tested.
We now show that $\lambda_{\max}^* \sim 1/\log(d)^2$.
\PropLargestEigenvalue*
\begin{proof}[Proof of \Cref{prop:largest-eigenvalue}]
    We first compute the Hessian of the loss at the optimum $\mW^*$.
    Since the objective decouples across the columns of $\mW$, the Hessian is block diagonal. 
    For a given context~$j$, 
    the per-word loss~$\ell_j(\vw_j)$~(see \Cref{prop:sequential-learning})
    is the cross-entropy loss with respect to the logits~$\vw_j$.
    Computing the Hessian of this loss yields:
    \begin{equation*}
        \nabla^2 \ell_j(\vw_j) = \diag(\vp_j) - \vp_j \vp_j^\top, 
        \quad \text{where} \quad 
        \vp_j = \softmax(\vw_j).
    \end{equation*}
    At the optimum $\mW^*$, 
    the predicted distribution perfectly matches the target conditional distribution, 
    meaning $\vp_j = [\pi_1, \ldots, \pi_d]^\top$. 
    Since the global loss is $\Loss(\mW) = \sum\!{}_{j=1}^d \pi_j \ell_j(\vw_j)$,
    multiplying the Hessian of~$\ell_j$ by the context frequency $\pi_j$ 
    gives the $j$-th block of the Hessian:
    \begin{equation*}
        \mB_j = \pi_j [ \diag(\vp_j) - \vp_j \vp_j^\top ]. 
    \end{equation*}
    We now derive bounds on $\lambda_{\max}^*$.
    For the upper bound, using that $\mB_j \preceq \pi_j \diag(\vp_j)$,
    \begin{equation*}
        \lambda_{\max}(\mB_j) \le \pi_j \max_k (\pi_{k|j}) = \pi_j \pi_{1|j}
        \le \pi_1 \pi_{1|1} = \frac{1}{H_d^2}.
    \end{equation*}
    For the lower bound, using that $\lambda_{\max}^* \geq \lambda_{\max}(\mB_1) \ge \vu^\top \mB_1 \vu$ for any unit vector $\vu$, 
    taking $\vu = \mathbf{e}_1$, 
    \begin{equation*}
        \lambda_{\max}^* \ge \mathbf{e}_1^\top \mB_1 \mathbf{e}_1 
        = \pi_1 (\pi_{1|1} - \pi_{1|1}^2) 
        = \frac{1}{H_d^2} \bigg( 1 - \frac{1}{H_d} \bigg).
    \end{equation*}
    The result follows, as both the upper and lower bounds scale as $1/\log(d)^2$.
\end{proof}

\subsubsection{Invariants of the weights and normalizer}
\label{apx:gd-gf-preliminary}

This section gives basic invariants of gradient descent
and gradient flow on the cross-entropy loss,
and describes the normalizer
which couples the weights in a given column $j$.
\begin{lemma}[Conservation of the sum of weights]
\label{lem:weight_conservation}
    For both gradient flow and gradient descent, 
    the sum of the weights in any column $j$ is conserved over time (with the common initialization):
    \begin{equation*}
        \sum_{k=1}^d w_{k, j}(t) = \sum_{k=1}^d w^{\mathrm{F}}_{k, j}(t) = 
        \sum_{k=1}^d w_{k, j}(0) 
        \qquad \forall j, t.
    \end{equation*}
\end{lemma}
\begin{proof}
    The gradient with respect to the weights in column $j$ 
    is orthogonal to the all-ones vector,
    \begin{equation*}
        \langle\mathbf{1}, \nabla_{\vw_j} \Loss(\mW)\rangle 
        = \sum_{k=1}^d \pi_j \paren{ p_{k|j} - \pi_{k|j} }
        = \pi_j (1 - 1) = 0,
    \end{equation*}
    so the sum of the weights in a column
    is conserved over time for gradient flow or gradient descent.
\end{proof}

To derive our result on the normalizer,
we use the implicit solution of the gradient flow dynamics 
given in \Cref{prop:exact_W_solution}, which we now prove.
\PropExactWSolution*
\begin{proof}[Proof of \Cref{prop:exact_W_solution}]
We fix a column $j$ and drop the index $j$ for readability,
using the effective step-size $\eta_{\text{eff}} = \eta \pi_j$.
We introduce $y_k(t) := \exp(-w^{\mathrm{F}}_k(t))$. 
Differentiating and substituting the gradient flow \eqref{eq:gradient_flow_ODE} yields:
\begin{equation*}
    \dot y_k(t) 
    = -y_k(t) \dot w^{\mathrm{F}}_k(t) = \eta_{\text{eff}} \, y_k(t) \left( \frac{e^{w^{\mathrm{F}}_k(t)}}{Z^{\mathrm{F}}(t)} - \pi_k \right) 
    = \eta_{\text{eff}} \left( \frac{1}{Z^{\mathrm{F}}(t)} - \pi_k y_k(t) \right),
\end{equation*}
where we used $y_k(t) e^{w^{\mathrm{F}}_k(t)} = 1$. Rearranging gives the linear first-order ODE:
\begin{equation*}
    \dot y_k(t) + \eta_{\text{eff}} \pi_k y_k(t) = \frac{\eta_{\text{eff}}}{Z^{\mathrm{F}}(t)}.
\end{equation*}
We can then solve it as a linear ODE. Recalling $y_k(t) = \exp(-w^{\mathrm{F}}_k(t))$, we obtain the result.
\end{proof}

We can now establish the result that will be used 
in multiple proofs in the rest of the appendix, 
that the normalizer satisfies $1\le Z_j(t)\le H_d$ under gradient descent
and gradient flow.
\begin{lemma}
\label{lem:Z_bounds_unified}
    Assuming the initialization $w_{k, j}(0) = -\log(d)$
    and the step-size is~\smash{$\eta \leq H_d^2$},
    the normalizer~$Z_j(t)=\sum_k e^{w_{k, j}(t)}$ 
    satisfies the following bounds under gradient descent, 
    \aligns{ 
        1 \le Z_j(t) \le H_d, \quad \text{ for all } j \text{ and } t.
    }
    The same holds for gradient flow $\mW^{\mathrm{F}}(t)$ partition function $Z^{\mathrm{F}}_j(t)$ 
    at any $t\ge0$.
\end{lemma}
\begin{proof}
We drop the column index $j$ for readability, denoting $\eta_{\text{eff}} = \eta_{j, \text{eff}} = \eta \pi_j $ and $\pi_k = \pi_{k|j}$.

\textbf{Lower bound (Both cases).}
Jensen's inequality and the sum invariance~(\Cref{lem:weight_conservation}) give
\begin{equation*}
    \sum_{k=1}^d \exp(w_k) 
    = d \sum_{k=1}^d \frac{1}{d} \exp(w_k) 
    \ge d \exp\biggl( \frac{1}{d} \sum_{k=1}^d w_k\biggr) = d \exp(-\log(d)) = 1.
\end{equation*}
\textbf{Upper bound for the continuous case.} 
Consider any time interval $[0, T]$. Since $Z^{\mathrm{F}}(t)$ is continuous, 
it reaches its maximum at some time $t^*$. 
Let~$Z^{\mathrm{F}}_{\max} = Z^{\mathrm{F}}(t^*)$. 
By \Cref{prop:exact_W_solution} and bounding~$Z^{\mathrm{F}}(s) \le Z^{\mathrm{F}}_{\max}$ 
inside the integral, we obtain:
\begin{equation*}
    Z^{\mathrm{F}}_{\max} \le \sum_{k=1}^d \frac{e^{\eta_{\text{eff}} \pi_k t^*}}{d + \frac{\eta_{\text{eff}}}{Z^{\mathrm{F}}_{\max}} \int_0^{t^*} e^{\eta_{\text{eff}} \pi_k s} \, \dif{s}} = \sum_{k=1}^d \frac{e^{\eta_{\text{eff}} \pi_k t^*}}{d + \frac{1}{\pi_k Z^{\mathrm{F}}_{\max}} \left( e^{\eta_{\text{eff}} \pi_k t^*} - 1 \right)}.
\end{equation*}
Dividing both sides by $Z^{\mathrm{F}}_{\max}$ and multiplying the numerator and denominator by $\pi_k$, we obtain:
\begin{equation*}
    1 \le \sum_{k=1}^d \frac{\pi_k}{1 + e^{-\eta_{\text{eff}} \pi_k t^*} (d Z^{\mathrm{F}}_{\max} \pi_k - 1)}.
\end{equation*}
Assume that $Z^{\mathrm{F}}_{\max} > H_d$,
which will lead to a contradiction, showing $Z^{\mathrm{F}}(t) \le H_d$.
The term in the denominators satisfies:
\begin{equation*}
    d Z^{\mathrm{F}}_{\max} \pi_k - 1 
    > d H_d \left( \frac{1}{k H_d} \right) - 1 = \frac{d}{k} - 1 
    \geq 0.
\end{equation*}
Because $\exp\paren{-\eta_{\text{eff}} \pi_k t^*}$ is strictly positive, 
the denominator of every fraction in the sum is greater than $1$. 
This leads to a contradiction, 
as for some $c_1, \ldots, c_{d} > 1$, we have
\aligns{
    1 \leq \sum_{k=1}^d \frac{\pi_k}{c_k} < \sum_{k=1}^d \pi_k = 1.
}

\textbf{Upper bound for the discrete case.} 
The discrete update rule is 
\aligns{
    w_k(t+1) = w_k(t) - \eta_{\text{eff}}
    \big(
        p_{k}(t) - \pi_k
    \big).
}
Letting $y_k(t) = \exp(-w_k(t))$ 
and using the inequality $e^x \ge 1+x$ gives
\begin{equation*}
    y_k(t+1) 
    = y_k(t) \exp\paren{
        \eta_{\text{eff}} \paren{p_k(t) - \pi_k}
    }
    \ge y_k(t) \paren{
        1 + \eta_{\text{eff}} \paren{p_k(t) - \pi_k}
    }.
\end{equation*}
Using $p_k(t) = {1}/(y_k(t) Z(t))$, 
this becomes $y_k(t+1) \ge y_k(t) (1 - \eta_{\text{eff}} \pi_k) + {\eta_{\text{eff}}}/{Z(t)}$. 
Unrolling this inequality from $0$ to 
$t^* = \argmax_{t =0, \ldots, T} Z(t)$,
using that $1 - \eta_{\text{eff}} \pi_k \geq 1 - 1/(kj) \ge 0$, 
and bounding~$Z(s) \le Z_{\max}$ inside the sum gives:
\begin{equation*}
    y_k(t^*) \ge d(1-\eta_{\text{eff}}\pi_k)^{t^*} + \frac{\eta_{\text{eff}}}{Z_{\max}} \sum_{s=0}^{t^*-1} (1-\eta_{\text{eff}}\pi_k)^s = d(1-\eta_{\text{eff}}\pi_k)^{t^*} + \frac{1 - (1-\eta_{\text{eff}}\pi_k)^{t^*}}{Z_{\max} \pi_k}.
\end{equation*}
Injecting this lower bound 
back into the definition~$Z_{\max} = \sum_{k=1}^d \frac{1}{y_k(t^*)}$ 
and rearranging the terms as we did for the continuous case, we get:
\aligns{
    1 \le \sum_{k=1}^d \frac{\pi_k}{1 + (1-\eta_{\text{eff}}\pi_k)^{t^*} (d Z_{\max} \pi_k - 1)}.
}
We conclude with the same contradiction argument as in the continuous case.
\end{proof}
We note that similar bounds can be obtained 
under different uniform initializations.
The choice of~$w_{k, j}(0) = -\log(d)$ is for simplicity,
as it gives $Z_j(0)=Z^{\mathrm{F}}_j(0)=1$.

\subsection{Gradient descent and gradient flow}
\label{apx:gd-gf}

The goal of this section is to prove~\Cref{th:flow_approx},
the equivalence between gradient descent and gradient flow 
on the linear bigram problem with cross-entropy loss~(\Cref{def:bigram_model}).
\ThmFlowApprox*

\begin{description}[leftmargin=0em]
    \item[\Cref{apx:gd-gf-big-vs-small-step-size}] 
    shows that the effective step-size is large only on a few context words, 
    and that the contribution of these words to the relative error vanishes as $d \to \infty$,
    meaning that the analysis can focus on the remaining context words where the
    effective step-size is small.
    \item[\Cref{apx:gd-gf-difference}] 
    bounds the difference between gradient descent 
    and gradient flow as a function of the variation of the predicted probabilities
    over the gradient flow trajectory.
    \item[\Cref{apx:gd-gf-combining}] 
    uses the results from the previous two sections 
    to prove \Cref{th:flow_approx},
    assuming some bounds on the variation of the predicted probabilities
    that will be proved in \Cref{apx:gf-properties}.
\end{description}

\subsubsection{Restricting to small step-sizes}
\label{apx:gd-gf-big-vs-small-step-size}

An obvious issue with approximating gradient descent by
gradient flow is that the step-size we use,~{$\eta = H_d^2 \sim \log(d){}^2$},
diverges as~{$d \to \infty$}. 
The goal of this section is to show that this is not a problem.
The effective step-size for the $j$th context word is~$\eta_j = H_d/j$,
meaning that it is small when~{$j \gg H_d$}.
While the step-size is large for the first words,
Zipf's law is sufficiently heavy-tailed
to make their contribution to the relative error vanish as $d \to \infty$,
as formalized in the next~theorem.
\begin{theorem}
The fraction of relative error attributed 
to the first $\lfloor H_d^2 \rfloor$ context words 
is negligible in high dimension
if $\eta \leq H_d^2$.
That is, letting 
$\ell_j$ be the per-column loss (\Cref{prop:sequential-learning}),
\begin{equation*}
    \frac{1}{\Loss(\mW(0)) - \Loss(\mW^*)}\sum_{j=1}^{\lfloor H_d^2 \rfloor} \pi_j 
    \paren{\ell_j(\mW(t)[:,j]) - \ell_j(\mW^*[:,j])}
    = O\paren{\frac{\log\log(d)}{\log(d)}},
\end{equation*}
for both gradient descent ($\mW$) and gradient flow ($\mW^{\mathrm{F}}$)
when initialized at $w_{k, j}(0) = -\log(d)$.
\end{theorem}
\begin{proof}
This holds at initialization
because the initial error is $O(\log(d))$ (\Cref{claim:initial_error}),
which also applies for each context word,
meaning that 
\aligns{
    \sum_{j=1}^{\lfloor H_d^2 \rfloor} \pi_j 
    \paren{\ell_j(\mW(0)[:,j]) - \ell_j(\mW^*[:,j])}
    = O(\log(d)) \sum_{j=1}^{\lfloor H_d^2 \rfloor} \pi_j,
    \,\, \text{ and } \,\,
    \sum_{j=1}^{\lfloor H_d^2 \rfloor} \pi_j 
    \sim 2\frac{\log\log(d)}{\log(d)}.
}
Combining those results, we get that
\aligns{
    \frac{1}{\Loss(\mW(0)) - \Loss(\mW^*)}\sum_{j=1}^{\lfloor H_d^2 \rfloor} \pi_j 
    \paren{\ell_j(\mW(0)[:,j]) - \ell_j(\mW^*[:,j])}
    = O\paren{\frac{\log\log(d)}{\log(d)}} \xrightarrow[d \to \infty]{} 0.
}
It remains to show that the error of any one context does not 
grow larger than $O(\log(d))$ over time.
We first establish a lower bound on the weights $w_{k, j}(t)$. 
To simplify notation, we drop the column index $j$ for readability
and write $\vw$ for the single column $\vw_j$, 
setting~{$\eta_{\text{eff}} = \eta \pi_j$} 
and~{$\pi_k = \pi_{k|j}$}.
The discrete update rule is~$w_k(t+1) = w_k(t) - \eta_{\text{eff}}(p_k(t) - \pi_k)$ 
so the weight $w_k$ decreases if and only if~$p_k(t) > \pi_k$. 
Suppose $w_k$ decreases at step $t^*$, that is,
\begin{equation*}
    w_k(t^*+1) = \log\paren{ p_k(t^*) Z(t^*) }
    - \eta_{\text{eff}} \paren{ p_k(t^*) - \pi_k } < w_k(t^*).
\end{equation*}
Consider the function $f(x) = \log(x \cdot Z(t^*)) - \eta_{\text{eff}}(x - \pi_k)$ 
defined on the interval $x \in [\pi_k, 1]$. 
Its second derivative is {$f''(x) = -1/x{}^2 < 0$}. 
Because $f$ is strictly concave, 
its minimum on this interval necessarily occurs at one of the boundaries. 
And because $Z \ge 1$ (\Cref{lem:Z_bounds_unified}):
\begin{align*}
    &\text{At } x = \pi_k: \quad f(\pi_k) = \log\big(\pi_k Z(t^*)\big) \ge \log \pi_k, \\
    &\text{At } x = 1: \quad f(1) = \log Z(t^*) - \eta_{\text{eff}}(1 - \pi_k) \ge -\eta_{\text{eff}}.
\end{align*}
Therefore, the weight is bounded below by $\min(\log \pi_k, -\eta_{\text{eff}})$
if it decreases.
To have a global bound that holds also for weights that might not decrease,
we can add the initial value of $w_k(0) = -\log(d)$ to the minimum, 
giving us the bound $w_k(t) \ge \min(-\log(d), \log \pi_k, -\eta_{\text{eff}})$
for any $t$.
As all three terms are negative, 
we have that the minimum is lower-bounded by the sum, giving
\begin{equation*}
    w_k(t) \ge -\log(d) + \log\pi_k -\eta_{\text{eff}}
    \geq -2\log(d) - \log H_d - \eta_{\text{eff}},
\end{equation*}
where the second inequality uses 
that $\log \pi_k \geq -\log(d) - \log H_d$.
Applying this bound to the loss 
and using the facts that $Z \le H_d$ (\Cref{lem:Z_bounds_unified}) 
and~$\eta_{\text{eff}} \le H_d$ gives
\begin{align*}
    \ell_j(\vw(t)) 
    = -\sum_k \pi_k w_k(t) + \log Z(t)
    &\le -\sum_k \pi_k (-2\log(d) - \log H_d - \eta_{\text{eff}}) + \log Z(t), 
    \\
    &= 2\log(d) + \log H_d + \eta_{\text{eff}} + \log Z(t) = O(\log(d)).
\end{align*}
The same argument holds for gradient flow, 
as the per-context loss is decreasing over time.
\end{proof}

\subsubsection{Trajectory bound between GF and GD}
\label{apx:gd-gf-difference}

The previous section establishes 
that the part of the loss corresponding to contexts
with a high effective step-size is negligible.
We can now focus on $j$ where $j > H_d^2$,
meaning~$\eta_{\text{eff}} = \eta \pi_j = H_d/j \lesssim 1/\log(d) \ll 1$,
where we can establish an equivalence between gradient descent and gradient flow.
Let $\vw(t)$ and $\vw^{\mathrm{F}}(t)$ 
be the weights at time $t$ for gradient descent and gradient flow, respectively, 
given a step-size~$\eta_{\text{eff}}$.
The objective of this section is to bound the difference between the two paths,
which we will do in $\ell_1$ norm, $\|\vw(t) - \vw^{\mathrm{F}}(t)\|_1$,
relative to some measure of the variation of the predicted probabilities along the gradient flow trajectory.
We first define the discrete and continuous operators
for an arbitrary column $j$, dropping the index for readability.

\begin{definition}
The operators $D$ and $C$ give~$\vw(t+1) = D(\vw(t))$ 
and~$\vw^{\mathrm{F}}(t+1) = C(\vw^{\mathrm{F}}(t))$,
\aligns{
    &\text{Discrete operator:} 
    & D(\vw) 
    &= \vw - \eta_{\text{eff}} \nabla \ell(\vw) 
    \\
    &\text{Continuous operator:} 
    & C(\vw) 
    &= \vw^{\mathrm{F}}(1), 
    \quad \text{where } \dot{\vw}^{\mathrm{F}}(s) 
    = -\eta_{\text{eff}}\nabla \ell(\vw^{\mathrm{F}}(s)),
    \quad \vw^{\mathrm{F}}(0)=\vw.
}
\end{definition}

We first show that gradient descent is non-expansive in $\ell_1$ norm.

\begin{lemma}[$\ell_1$ non-expansiveness of $D$]
\label{lem:nonexpansive}
If $\eta_{\text{eff}} < 1$, the operator $D$ is non-expansive in $\ell_1$ norm,
\begin{equation*}
    \|D(\vw_1) - D(\vw_2)\|_1 \le \|\vw_1 - \vw_2\|_1 
    \qquad \text{ for all } \vw_1, \vw_2 \in \mathbb{R}^d.
\end{equation*}
\end{lemma}

\begin{proof}
Integrating the Jacobian of \(D\) along the line segment from \(\vw_2\) to \(\vw_1\), we obtain
\begin{equation*}
    D(\vw_1) - D(\vw_2) = \parenbigg{\int_0^1 \mJ(u \vw_1 + (1-u)\vw_2) \, \dif{u} } (\vw_1-\vw_2),
\end{equation*}
where $\mJ(\vw) = I - \eta_{\text{eff}} \nabla^2 \ell(\vw)$. 
As discussed in \Cref{apx:gd-gf-basic-step-size}, 
the Hessian of the loss is given by~$\nabla^2 \ell(\vw) = \diag(\vp) - \vp \vp^\top$,
where $\vp = \softmax(\vw)$.
The $\ell_1$ operator norm of a matrix 
is its maximum absolute column sum ($\|A\|_{1\to1} = \max_j \sum_k |A_{kj}|$).
Since $\eta_{\text{eff}} \le 1$, 
every entry of $\mJ$ is non-negative,
so for an arbitrary column $j$,
\begin{equation*}
    \sum_{k=1}^d |J_{kj}| 
    = J_{jj} + \sum_{k \neq j} J_{kj} 
    = 1 - \eta_{\text{eff}} p_j(1 - p_j) + \eta_{\text{eff}} p_j \sum_{k \neq j} p_k = 1,
\end{equation*}
because probabilities sum to 1. Therefore, $\|\mJ(\vw)\|_1 \le 1$ and the operator is non-expansive.
\end{proof}

We now use this result to bound the difference between the paths 
taken by gradient descent and gradient flow, 
relating it to the variation of the softmax along the gradient flow trajectory.
\begin{theorem}
\label{thm:global_error}
Let $\vp^{\mathrm{F}}(s)$ denote the softmax probabilities 
along the continuous trajectory. 
Assuming identical initial conditions and a small effective step-size, $\eta_{\text{eff}} < 1$,
for every integer $t \ge 1$, we have:
\begin{equation*}
    \|\vw^{\mathrm{F}}(t) - \vw(t)\|_1 \le \eta_{\text{eff}} \int_0^t \|\dot{\vp}^{\mathrm{F}}(s)\|_1 \, \dif{s}.
\end{equation*}
\end{theorem}

\begin{proof}
Let $\ve_k := \vw^{\mathrm{F}}(k) - \vw(k)$ with $\ve_0=\boldsymbol{0}$. We can decompose the error at step $k+1$ as follows:
\begin{equation*}
    \ve_{k+1} = C(\vw^{\mathrm{F}}(k)) - D(\vw(k)) = \big[C(\vw^{\mathrm{F}}(k)) - D(\vw^{\mathrm{F}}(k))\big] + \big[D(\vw^{\mathrm{F}}(k)) - D(\vw(k))\big].
\end{equation*}
Taking $\ell_1$ norms and using the non-expansiveness of $D$ (\Cref{lem:nonexpansive}) on the second term gives:
\begin{equation*}
    \|\ve_{k+1}\|_1 \le \|C(\vw^{\mathrm{F}}(k)) - D(\vw^{\mathrm{F}}(k))\|_1 + \|\ve_k\|_1.
\end{equation*}
We apply Taylor's theorem to the continuous flow $f(u) := \vw^{\mathrm{F}}(k+u)$, which gives:
\begin{equation*}
    C(\vw^{\mathrm{F}}(k)) - D(\vw^{\mathrm{F}}(k)) = \eta_{\text{eff}}^2\int_0^1 (1-u)\,\nabla^2 \ell(\vw^{\mathrm{F}}(k+u))\,\nabla \ell(\vw^{\mathrm{F}}(k+u))\,\dif{u}.
\end{equation*}
The time derivative of the softmax is
\begin{align*}
    \dot{\vp}^{\mathrm{F}}(s)
    &= \nabla^2 \ell(\vw^{\mathrm{F}}(s))\,\dot{\vw}^{\mathrm{F}}(s) \\
    &= -\eta_{\text{eff}}\,\nabla^2 \ell(\vw^{\mathrm{F}}(s))\,\nabla \ell(\vw^{\mathrm{F}}(s)).
\end{align*}
Substituting this into our Taylor expansion simplifies the expression to:
\begin{equation*}
    C(\vw^{\mathrm{F}}(k)) - D(\vw^{\mathrm{F}}(k)) = -\eta_{\text{eff}}\int_0^1(1-u)\,\dot{\vp}^{\mathrm{F}}(k+u)\,\dif{u}.
\end{equation*}
Since $1-u \le 1$ on $[0,1]$, taking the $\ell_1$ norm bounds the local error by:
\begin{equation*}
    \|C(\vw^{\mathrm{F}}(k)) - D(\vw^{\mathrm{F}}(k))\|_1 \le \eta_{\text{eff}}\int_0^1 \|\dot{\vp}^{\mathrm{F}}(k+u)\|_1\,\dif{u}.
\end{equation*}
Telescoping the recurrence 
$\Vert{}\ve_{k+1}\Vert{}_1 \le \eta_{\text{eff}} \int_0^1 \Vert{}\dot{\vp}^{\mathrm{F}}(k+u)\Vert{}_1\,\dif{u} + \Vert{}\ve_k\Vert{}_1$ 
from $k=0$ to $t-1$, substituting $s=k+u$, and concatenating the integrals 
concludes the proof.
\end{proof}

The step that remains is to bound 
the total variation of the softmax along the gradient flow trajectory.
This requires a more detailed analysis of the gradient flow dynamics,
which we defer to \Cref{apx:gf-properties}.
In the meantime, we state the result here.
\begin{restatable}{lemma}{globalbound}
    \label{lem:gradient-flow-properties}
    The total variation of the softmax along the gradient flow trajectory is bounded by:
    \[ \int_0^\infty \|\dot{\vp}^{\mathrm{F}}(t)\|_1 \, \dif{t} = O(\log \log d). \]
\end{restatable}

\subsubsection{Bounded error between gradient flow and gradient descent}
\label{apx:gd-gf-combining}

We can now combine the results of \Cref{apx:gd-gf-big-vs-small-step-size,apx:gd-gf-difference} 
to prove \Cref{th:flow_approx}, 
assuming the bounds on the variation of the softmax along the gradient flow trajectory
stated in \Cref{lem:gradient-flow-properties} hold.

\begin{theorem}
\label{thm:loss_bound}
For any context word such that the effective step-size is small,~$\eta_{\text{eff}} < 1/H_d$,
the difference in cross-entropy loss between gradient descent and gradient flow is bounded by:
\begin{equation*}
    |\ell(\vw(t)) - \ell(\vw^{\mathrm{F}}(t))| \le O\paren{\frac{\log \log d}{\log d}}.
\end{equation*}
\end{theorem}

\begin{proof}
    Using  \Cref{thm:global_error} in combination with \Cref{lem:gradient-flow-properties}, 
    we have that 
\begin{equation*}
    \| \vw(t) - \vw^{\mathrm{F}}(t) \|_1 = O(\eta_{\text{eff}} \log\log(d)).
\end{equation*}
To bound the difference in loss, 
we apply the Mean Value Theorem using the dual pairing 
of~$\ell_1$ and~$\ell_\infty$ norms at some intermediate point $\vw_u$:
\begin{equation*}
    |\ell(\vw(t)) - \ell(\vw^{\mathrm{F}}(t))| 
    \le \|\nabla \ell(\vw_u)\|_\infty \| \vw(t) - \vw^{\mathrm{F}}(t) \|_1.
\end{equation*}
The gradient of the cross-entropy loss is $\nabla \ell(\vw) = \vp - \pi$, 
where $\vp = \softmax(\vw)$. Since both are probabilities, $\norm{\nabla \ell(\vw)}_\infty \le 1$. 
Using that $\eta_{\text{eff}} < 1/H_d \sim 1/\log(d)$ then gives
\begin{equation*}
    |\ell(\vw(t)) - \ell(\vw^{\mathrm{F}}(t))| = 
    O\parenbigg{\frac{\log \log d }{\log d }}.
    \qedhere
\end{equation*}
\end{proof}

\Cref{th:flow_approx} then follows as a corollary;
the fraction of the relative error coming from the first~$j \leq H_d^2$ columns 
is bounded by~$O(\log\log(d)/\log(d))$ from \Cref{apx:gd-gf-big-vs-small-step-size},
and the fraction of the relative error coming 
from the $j > H_d^2$ columns is bounded by~$O(\log\log(d)/\log(d)^2)$ 
from \Cref{thm:loss_bound} 
after normalizing and summing over all $j > H_d^2$.

\subsection{Properties of gradient flow}
\label{apx:gf-properties}

The goal of this section is to prove \Cref{lem:gradient-flow-properties},
which bounds the total variation of the softmax along the gradient flow trajectory.
All the results in this section are for the gradient flow dynamics,
for an arbitrary column~\smash{$\vw^\mathrm{F}$}
with predicted probabilities~\smash{$\vp^\mathrm{F}$}.
\globalbound*

\begin{figure}
    \centering
    \includegraphics[width=\linewidth]{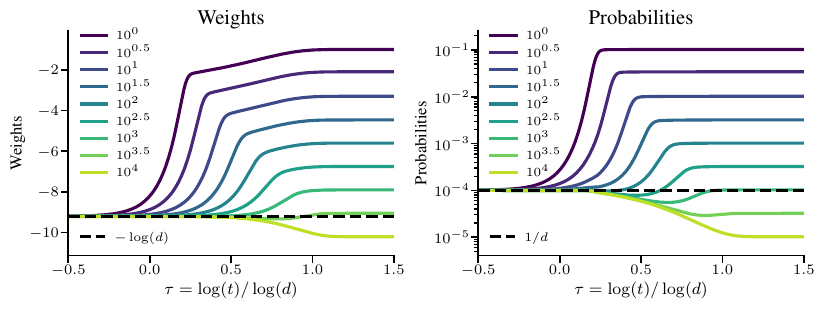}
    \caption{
        The dynamics under gradient flow
        are either monotonically increasing
        for the most likely words, 
        monotonically decreasing for the least likely words,
        or first decreasing and then increasing for the intermediate words.
        Weights $w^{\mathrm{F}}_k(t)$ (left) and probabilities $p_k(t)$ (right)
        for $d=10^4$ words.
    }
    \label{fig:apx-one-change}
\end{figure}

To bound how much the predicted probabilities change over time, 
we first need to understand the dynamics in more detail; 
specifically, how often the derivatives of the weights change sign. 
Empirically, the dynamics
are either monotonically increasing for frequent words, 
monotonically decreasing for rare words, 
or first decreasing and then increasing for intermediate words,
as shown in \Cref{fig:apx-one-change}.
This section will formalize this observation.
\begin{description}[leftmargin=0em]
    \item[\Cref{apx:gf-properties-head-tail}] 
    shows that each weight changes direction at most once.
    \item[\Cref{apx:gf-properties-bounds}] 
    uses this structure to bound the total variation of the probabilities
    (\Cref{lem:gradient-flow-properties}).
\end{description}

\subsubsection{Dynamics of the weights and normalizer}
\label{apx:gf-properties-head-tail}

This section establishes properties of the weights and normalizer
under gradient flow.
We start with the strict ordering of the predicted probabilities.
\begin{lemma}
    \label{lem:strict_order}
    The predicted probabilities are strictly ordered
    after initialization,
    \aligns{
        p_1(t) > p_2(t) > \dots > p_d(t) 
        \quad \text{ for all } \quad t > 0.
    }
\end{lemma}
\begin{proof}
    Pick two indices $j<k$ and consider the gap $g(t) := w^{\mathrm{F}}_j(t) - w^{\mathrm{F}}_k(t)$,
    such that
    \aligns{
        \dot g(t) = \eta_{\mathrm{eff}}(\pi_j - \pi_k) - \eta_{\mathrm{eff}}(p_j(t) - p_k(t)). 
    }
At $t=0$, $g(0) = 0$ and $\dot g(0) = \eta_{\mathrm{eff}}(\pi_j-\pi_k) > 0$, 
so $g(t)>0$ for small enough $t>0$. 
Our goal is to show that $g(t) > 0$ for all $t > 0$.
Suppose, for contradiction, that $g(t)$ first crosses $0$ at time~$t_0>0$.
Since $g(t) > 0$ for $0<t<t_0$ and $g(t_0) = 0$, 
we have that $\dot g(t_0) \leq 0$ by differentiability.
However, at the crossing, $g(t_0) = 0$, so $p_j(t_0) = p_k(t_0)$ and
$\dot g(t_0) = \eta_{\mathrm{eff}}(\pi_j - \pi_k) > 0$.
We arrived at a contradiction, 
so the assumption that $t_0$ exists is false, and $g(t) > 0$ for all $t>0$.
\end{proof}

The dynamics of the weights are given by~$\dot w^{\mathrm{F}}_k(t) = \eta_{\mathrm{eff}}(\pi_k - p_k(t))$.
To describe the dynamics, it will be useful to partition the indices into two sets:
those whose predicted probabilities are below their target,~$p_k(t) \leq \pi_k$, 
and whose weights are increasing (which we call the head) 
and those with~$p_k(t) > \pi_k$ whose weights are decreasing (which we call the tail).
\begin{definition}
    We define the ratio $x_k(t)$ 
    between the predicted probability $p_k(t)$
    and the target probability $\pi_k$: $ x_k(t) := {p_k(t)}/{\pi_k}$.
    We partition the indices into two sets: 
    \begin{equation*}
        \mathcal{H}(t) = \{k \mid x_k(t) \le 1\} \quad \text{and} \quad \mathcal{T}(t) = \{k \mid x_k(t) > 1\}.
    \end{equation*}
    \begin{itemize}[leftmargin=2.0em]
        \item The head $\mathcal{H}(t)$
        contains indices which should increase, 
        $p_k(t) \leq \pi_k$ (equivalently,~$x_k(t) \le 1$).
        \item The tail $\mathcal{T}(t)$
        contains indices which should decrease, 
        $p_k(t) > \pi_k$ (equivalently,~$x_k(t) > 1$).
    \end{itemize}
\end{definition}

To prove that the normalizer is nondecreasing, 
we will need the head and tail to remain contiguous blocks of indices.
We first show that the tail elements are ordered, 
which means that a higher-index tail element 
cannot transition to the head before a lower-index one does.

\begin{lemma}[Dynamics of the weights]
    \label{lem:gf-properties}
    For gradient flow initialized uniformly at~$w^{\mathrm{F}}_k(0) = -\log(d)$ for every $k$, the following properties hold:
    \begin{enumerate}[
        label=(\thelemma.\arabic*),
        ref={\thelemma.\arabic*},
        leftmargin=4.5em
        ]
        \crefalias{enumi}{property}
        \item 
        \label{lem:tail_order}
        Only the smallest index in the tail can leave the tail at any time.
        \item \label{lem:head_absorbing} Once an index enters the head, it remains in the head.
        \item 
        \label{lem:Z_monotone_continuous}
        The normalizer $Z^{\mathrm{F}}(t)$ is monotone, $\dot Z^{\mathrm{F}}(t) \ge 0$ for all $t \ge 0$.
    \end{enumerate}
\end{lemma}

\begin{proof}
    \textbf{Tail ordering (\Cref{lem:tail_order}).}
    To show that only the smallest index in the tail can leave, 
    we will show that the ratios $x_k(t)$ remain ordered while they are in the tail;
    if two indices $j < k$ are in the tail at initialization, then~$x_j(t) < x_k(t)$ 
    until~$x_j(t)$ leaves the tail.
    The later argument will show that the head is absorbing, 
    so no index can enter the tail after initialization.
    Define the gap between the two ratios as~$g(t):=x_k(t)-x_j(t)$,
    which under uniform initialization satisfies $g(0)>0$.

    Suppose, for contradiction, 
    that $g$ first reaches zero at some $t_0$
    while $x_j(t)$ has not left the tail,
    that is,~$x_j(t) > 1$ for $0\le t\leq t_0$.
    As $g(0) > 0$ and $t_0$ is the first time $g$ reaches zero, 
    we must have~$\dot g(t_0) \leq 0$ by differentiability.
    However, we have that~$x_j(t_0) = x_k(t_0) \eqdef x > 1$,
    and 
    \[
        \dot x_r(t)
        =x_r(t)\left[
            \eta_{\mathrm{eff}}\pi_r(1-x_r(t))-\frac{\dot Z^{\mathrm{F}}}{Z^{\mathrm{F}}}
        \right],
        \quad \text{ gives } \quad
        \begin{aligned}
        \dot g(t_0)
        &=\eta_{\mathrm{eff}} x(1-x)(\pi_k-\pi_j),\\
        &=\eta_{\mathrm{eff}} x(x-1)(\pi_j-\pi_k)>0.
        \end{aligned}
    \]
    This contradicts the fact that $\dot g(t_0) \leq 0$,
    so the assumption that $t_0$ exists is false,
    and the ratios cannot cross while $j$ remains in the tail,
    so the tail elements remain ordered.

    \textbf{Temporary monotonicity of $Z^{\mathrm{F}}$.}
    We first establish that $\dot Z^{\mathrm{F}}(t) \geq 0$ for a sufficiently small $t$. 
    The monotonicity of $Z^{\mathrm{F}}$ 
    implies that the elements in the head remain in the head, 
    which in turn extends the monotonicity of $Z^{\mathrm{F}}$ to all $t$.
    We know that $1 \leq Z^{\mathrm{F}}(t) \leq H_d$ for all $t \geq 0$ by~\Cref{lem:Z_bounds_unified}.
    At initialization, $Z^{\mathrm{F}}(0) = 1$ and
    \aligns{
        \dot Z^{\mathrm{F}}(0) 
        &= \sum_{k=1}^d \exp(w^{\mathrm{F}}_k(0)) \dot w^{\mathrm{F}}_k(0)
        = \eta_{\mathrm{eff}} \frac{1}{d} \sum_{k=1}^d \paren{\pi_k - \frac{1}{d}} = 0,
        \\
        \ddot Z^{\mathrm{F}}(0)
        &= \sum_{k=1}^d \exp(w^{\mathrm{F}}_k(0)) \dot w^{\mathrm{F}}_k(0)^2 + \sum_{k=1}^d \exp(w^{\mathrm{F}}_k(0)) \ddot w^{\mathrm{F}}_k(0)
        = \eta_{\mathrm{eff}}^2 \frac{1}{d} \sum_{k=1}^d \paren{\pi_k - \frac{1}{d}}^2 > 0,
    }
    where we used that the sum of $\ddot w^{\mathrm{F}}_k(t)$ is 0 by conservation of the total weight~(\Cref{lem:weight_conservation}).
    These results imply that {$\dot Z^{\mathrm{F}}(t) > 0$} for small enough $t>0$.

    \textbf{Head is absorbing (\Cref{lem:head_absorbing}).}
    We first prove that the head is absorbing on the interval where~$Z^{\mathrm{F}}$ is nondecreasing,
    which we call $[0,T^*]$ where 
    \[
        T^*:=\sup\{T\geq 0:\dot Z^{\mathrm{F}}(t)\geq 0\text{ for all }t\in[0,T]\}.
    \]
    We have $T^* > 0$ by the previous argument,
    and the next part will show that this interval is all of~$[0,\infty)$.
    On $[0,T^*]$, we want to show that an index $k$ 
    cannot go from $x_k \leq 1$ to $x_k > 1$.
    Suppose, by contradiction, that 
    there are times $t_0 < t_1 \leq T^*$ 
    such that~$x_k(t_0) \leq 1$ and~$x_k(t_1) > 1$.
    Let~$t_{\mathrm{last}} \in [t_0, t_1]$ be the last time 
    that $x_k(t_{\mathrm{last}}) = 1$,
    such that $x_k(t) > 1$ for all $t \in (t_{\mathrm{last}}, t_1]$.
    Then, over the interval $(t_{\mathrm{last}}, t_1]$,
    the dynamics give that 
    \aligns{
        \dot x_k(t)
        =\eta_{\mathrm{eff}}\pi_k x_k(t) \paren{1-x_k(t)} - \frac{\dot Z^{\mathrm{F}}(t)}{Z^{\mathrm{F}}(t)} x_k(t)
        \leq\eta_{\mathrm{eff}}\pi_k x_k(t) \paren{1-x_k(t)}
        < 0,
    }
    where the first inequality uses that~$\dot Z^{\mathrm{F}}(t) \geq 0$ 
    on~$[0,T^*]$ and the second inequality uses that~$x_k(t) > 1$
    on~$(t_{\mathrm{last}}, t_1]$.
    As $x_k$ is strictly decreasing on $(t_{\mathrm{last}}, t_1]$,
    we cannot have that $x_k(t_1) > x_k(t_{\mathrm{last}})$,
    and hence $x_k(t_1) > 1$ is impossible
    as long as $\dot Z^{\mathrm{F}}(t) \geq 0$ on $[0,T^*]$.

    \textbf{Normalizer is monotone (\Cref{lem:Z_monotone_continuous}).}
    We now show that $Z^{\mathrm{F}}$ is monotone for all time, 
    which will complete the proof of the previous claim.
    To do so, we use the fact that the head and tail 
    form contiguous blocks, 
    that is, there is an index $m(t)$ such that 
    \[
        \mathcal H(t)=\{1,\dots,m(t)\},\qquad
        \mathcal T(t)=\{m(t)+1,\dots,d\}
        \quad \text{ for all } \quad 
        0\leq t\leq T^*.
    \]
    This holds at initialization since the predicted probabilities are uniform 
    and is preserved by the ordering of the tail and 
    absorbing property of the head (\cref{lem:tail_order,lem:head_absorbing}).
    Such a split exists and both the head and tail are non-empty
    while $\vp^{\mathrm{F}}(t) \neq \pi$.
    If $\vp^{\mathrm{F}}(T^*) = \pi$, then the flow has converged and~$Z^{\mathrm{F}}(t)$
    is constant for all $t \geq T^*$, 
    contradicting the definition of $T^*$ as the supremum.

    To show that $\dot Z^{\mathrm{F}} \geq 0$ beyond $T^*$, 
    suppose for contradiction that $T^*<\infty$.
    The dynamics of $\dot Z^{\mathrm{F}}$ are
    \aligns{
        \dot Z^{\mathrm{F}}(t)
        &=\eta_{\mathrm{eff}} Z^{\mathrm{F}}(t) \sum_{k=1}^d p_k(t) \paren{\pi_k-p_k(t)}
        = \eta_{\mathrm{eff}} Z^{\mathrm{F}}(t) \sum_{k=1}^d \paren{p_k(t)-c}\paren{\pi_k-p_k(t)},
    \intertext{for any $c$, since $\pi_k$ and $p_k$ are both distributions that sum to $1$, and}
        &= 
        \eta_{\mathrm{eff}} Z^{\mathrm{F}}(t) \paren{
            \sum_{k=1}^{m(t)} \paren{p_k(t)-c}\paren{\pi_k-p_k(t)}
            + \sum_{k=m(t)+1}^{d} \paren{p_k(t)-c}\paren{\pi_k-p_k(t)}
        }.
    }
    By the strict ordering property~(\cref{lem:strict_order}), 
    there must exist $c$ such that $p_{m(t)+1}(t)<c<p_{m(t)}(t)$.
    This means that both factors in the sum have the same sign, as
    \aligns{
        1 \leq k \leq m(t): &\quad p_k(t)-c \geq 0, \quad \pi_k-p_k(t) \geq 0,\\
        m(t)+1 \leq k \leq d: &\quad p_k(t)-c < 0, \quad \pi_k-p_k(t) < 0.
    }
    So we must have that $\dot Z^{\mathrm{F}}(t) \geq 0$ for all $t \in [0,T^*]$.
    If~$\vp^{\mathrm{F}}(T^*) \neq \pi$, then $\dot Z^{\mathrm{F}}(T^*) > 0$,
    and there exists a small interval beyond $T^*$ where $\dot Z^{\mathrm{F}}(t) > 0$,
    contradicting the definition of $T^*$ as the supremum.
\end{proof}

\subsubsection{Bounds on the total variation of the softmax}
\label{apx:gf-properties-bounds}

We now have all the tools we need to bound the total variation of 
the probabilities along the trajectory.
\globalbound*
\begin{proof}
The derivative of the softmax is 
\aligns{
    \dot p_k(t) = p_k(t)
    \bigg(
        \dot w_k^\mathrm{F}(t) - \frac{\dot Z^\mathrm{F}(t)}{Z^\mathrm{F}(t)}
    \bigg).
}
Since $\dot Z^{\mathrm{F}}(t) \geq 0$ and $Z^{\mathrm{F}}(t) \geq 0$ (\Cref{lem:Z_monotone_continuous,lem:Z_bounds_unified}), 
we have that 
\aligns{
    \sum_{k=1}^d  \abs{\dot p_k(t)} 
    &\leq 
    \frac{\dot Z^{\mathrm{F}}(t)}{Z^{\mathrm{F}}(t)} + \sum_{k=1}^d  p_k(t)\abs{\dot w^{\mathrm{F}}_k(t)},
    \\ 
    &=
    \frac{\dot Z^{\mathrm{F}}(t)}{Z^{\mathrm{F}}(t)}
    + \sum_{k=1}^d p_k(t)\bigl[\dot w^{\mathrm{F}}_k(t)+2(-\dot w^{\mathrm{F}}_k(t))_+\bigr]
    =
    2 \frac{\dot Z^{\mathrm{F}}(t)}{Z^{\mathrm{F}}(t)}
    + \sum_{k=1}^d 2p_k(t) (-\dot w^{\mathrm{F}}_k(t))_+,
}
where we used $\abs{x} = x + 2(-x)_+$ where $(\cdot)_+ = \max(\cdot,0)$ 
and $\sum_{k=1}^d p_k \dot w^{\mathrm{F}}_k = \dot Z^{\mathrm{F}}/Z^{\mathrm{F}}$.
Integrating and using the bound on the normalizer from \Cref{lem:Z_bounds_unified} gives
\aligns{
    \int_0^T 
    \frac{\dot Z^{\mathrm{F}}(t)}{Z^{\mathrm{F}}(t)} \, \dif{t}
    = \log Z^{\mathrm{F}}(T) \leq \log H_d = O(\log \log d ).
}
By \Cref{lem:gf-properties}, each coordinate has at most one decreasing interval,
from $t=0$ to $t=t_k^*$. 
\aligns{
    \int_0^T p_k(t)(-\dot w_k^{\mathrm{F}}(t))_+\,\dif{t}
    &= 
    - \int_0^{t_{k}^*} p_k(t) \dot w_k^{\mathrm{F}}(t) \,\dif{t},
    \\
    &\leq 
    -\int_{0}^{t_k^*}
    e^{w_k^{\mathrm{F}}(t)} \dot w_k^{\mathrm{F}}(t) \,\dif{t}
    =
    e^{w_k^\mathrm{F}(0)}- e^{w_k^\mathrm{F}(t_{k}^*)}
    \le e^{w_k^{\mathrm{F}}(0)}=\frac{1}{d},
}
where the inequality uses that $Z^\mathrm{F}(t) \geq 1$.
Summing over coordinates gives, uniformly in $T$,
\[
    \int_0^T\|\dot{\vp}^{\mathrm{F}}(t)\|_1\,\dif{t}
    \le2\log H_d+2=O(\log\log d).
    \qedhere
\]
\end{proof}

\subsection{Gradient flow and exponential flow}
\label{apx:gf-ge}

We now have established that gradient descent is well-approximated by gradient flow.
However, this is not sufficient to get closed-form solutions for the loss gap, 
as the gradient flow dynamics are still nonlinear and can only be solved 
implicitly, as in \cref{prop:exact_W_solution}. 
We repeat the statement of \Cref{prop:exact_W_solution} here for convenience:
\PropExactWSolution*
The solution is still implicit because the gradient flow dynamics,
\aligns{
    \dot w^{\mathrm{F}}_{k, j}(t) 
    &= - \eta \pi_j \parenbigg{\frac{\exp(w^{\mathrm{F}}_{k, j}(t))}{Z^{\mathrm{F}}_j(t)} - \pi_{k|j}},
}
are coupled through the normalizer $Z^{\mathrm{F}}_j(t)$.
However, we have shown that \smash{$Z^{\mathrm{F}}_j(t)$} is bounded
and does not change much over time, 
as \smash{$1 \le Z^{\mathrm{F}}_j(t) \le H_d$} for all $t \ge 0$ by \Cref{lem:Z_bounds_unified}.
This motivates replacing \smash{$Z^{\mathrm{F}}_j(t)$} with $1$,
giving the exponential flow dynamics:
\aligns{
    w^{\mathrm{E}}_{k, j}(0) = -\log(d), \qquad
    \dot w^{\mathrm{E}}_{k, j}(t) 
    = - \eta \pi_j \paren{ \exp(w^{\mathrm{E}}_{k, j}(t)) - \pi_{k|j}}.
}
Those dynamics can be solved in closed form, 
giving the solution 
\alignn{
    \exp\paren{w^{\mathrm{E}}_{k, j}(t)}
    &= \frac{ \exp\paren{\eta \pi_j \pi_{k|j} t}}{
        d  + \eta\pi_j \int_0^t \exp\paren{\eta \pi_j \pi_{k|j} s} \dif{s}
    }
    = \frac{ \exp\paren{\eta \pi_j \pi_{k|j} t}}{
        d  + \frac{1}{\pi_{k|j}}\paren{\exp\paren{\eta \pi_j \pi_{k|j} t}-1}
    }.
    \label{eq:exp_flow_solution}
}
We now can prove \cref{lem:equivalence_softmax_exp}, 
which shows that the error between 
the dynamics of the loss under the standard gradient flow 
and exponential flow are asymptotically small.
\lemEquivsoftmaxExp*
\begin{proof}[Proof of \Cref{lem:equivalence_softmax_exp}]
    We first show that the difference between the exponential 
    and gradient flow 
    trajectories~$\Delta_{k, j}(t) \defeq w^{\mathrm{F}}_{k, j}(t) - w^{\mathrm{E}}_{k, j}(t)$,
    is on the order $\abs*{\Delta_{k, j}(t)} \leq \log H_d$.
    \aligns{
        \Delta_{k, j}(t) 
        &=
        \log\parenbigg{\frac{
            d + A^{\mathrm{E}}_{j, k}
        }{
            d + A^\mathrm{F}_{j, k}
        }},
        \quad \text{ where } \quad
        \begin{array}{l}
            A^{\mathrm{E}}_{j, k} \defeq \eta \pi_j \! \int_0^t  \exp\paren{\eta \pi_j \pi_{k|j} s} \dif{s},\\
            A^{\mathrm{F}}_{j, k} \defeq \eta \pi_j \! \int_0^t \exp\paren{s\eta\pi_j\pi_{k\cond j}}/Z^{\mathrm{F}}_j(s) \dif{s}.
        \end{array}
    }
    Since \smash{$1 \leq Z^{\mathrm{F}}_j(s) \leq H_d$} by \Cref{lem:Z_bounds_unified},
    we know that~\smash{$A^\mathrm{E}_{j, k}/H_d \leq A^{\mathrm{F}}_{j, k} \leq A^\mathrm{E}_{j, k}$}.
    This gives the bound 
    \aligns{
        1
        \leq
            \frac{d + A^{\mathrm{E}}_{j, k}}
                 {d + A^{\mathrm{E}}_{j, k}}
        \leq
            \frac{d + A^{\mathrm{E}}_{j, k}}
                 {d + A^{\mathrm{F}}_{j, k}}
        \leq
            \frac{d + A^{\mathrm{E}}_{j, k}}
                 {d + A^{\mathrm{E}}_{j, k}/H_d}
        \leq
            \frac{d + A^{\mathrm{E}}_{j, k}}
                 {d/H_d + A^{\mathrm{E}}_{j, k}/H_d}
        \leq H_d,
    }
    and $0 \leq w^{\mathrm{F}}_{k, j}(t) - w^{\mathrm{E}}_{k, j}(t) \leq \log H_d$.
    The difference in the function values thus satisfies 
    \aligns{
        \ell(\vw^{\mathrm{F}}_j(t)) - \ell(\vw^{\mathrm{E}}_j(t))
        &= 
        \log\parenBigg{
            \frac{
                \sum_{k=1}^d \exp(w^{\mathrm{F}}_{k, j}(t))
            }{
                \sum_{k=1}^d \exp(w^{\mathrm{E}}_{k, j}(t))
            }
        } 
        - \sum_{k=1}^d \pi_{k|j} (w^{\mathrm{F}}_{k, j}(t) - w^{\mathrm{E}}_{k, j}(t)),
        \\ 
        &= 
        \log\parenbigg{
            \sum_{k=1}^d 
            p_{k|j}^{\mathrm{E}}(t)
            \exp(\Delta_{k, j}(t))
        } 
        - \sum_{k=1}^d \pi_{k|j} \Delta_{k, j}(t).
    }
    As both terms are $\leq \log H_d $, 
    we have that the error for one context 
    is bounded by~\smash{$\abs*{\ell(\vw^{\mathrm{F}}_j(t)) - \ell(\vw^{\mathrm{E}}_j(t))} \leq \log H_d = O(\log\log d)$}.
    Averaging over the $j$-th context 
    and dividing by the optimality gap at initialization 
    that scales like $\log(d)$ gives the result.
\end{proof}

\subsection{Asymptotic limits}
\label{apx:ge-limits}

We can now analyze the asymptotic behavior of the loss gap.
We first establish a sum-to-integral approximation for the exponential flow,
which will transfer to gradient descent by the equivalences established in previous sections, 
before analyzing the asymptotic behavior of the integral.

\begin{lemma}[Integral approximation]
\label{prop:euler}
For all $t\ge0$, uniformly in $t$,
\begin{align*}
    \Loss(\mW^{\mathrm{E}}(t))-\Loss^*
    &=
    \int_1^d\!\!\int_1^d\!
    \frac{1}{j H_d}
    \frac{1}{k H_d}
    \log\parenbigg{
        1+\parenbigg{\frac{d}{kH_d}-1}\exp\parenbigg{-\frac{t}{jk}}
    }
    \dif{k}\dif{j}
    +O(\log H_d).
\end{align*}
\end{lemma}

\begin{proof}
Using the exponential-flow solution~(\Cref{eq:exp_flow_solution}), the loss gap can be written as
\aligns{
    \Loss(\mW^{\mathrm{E}}(t))-\Loss^*
    &=
    \sum_{j=1}^d\sum_{k=1}^d F(j, k)
    +
    \sum_{j=1}^d\pi_j\log Z^{\mathrm{E}}_j(t),
    \\
    \text{ where } \quad 
    F(j, k)
    &=
    \frac{1}{j H_d} \frac{1}{k H_d}
    \log\parenbigg{
        1+\paren{\frac{d}{k H_d}-1}\exp\paren{-\frac{t}{j k}}
    }.
}
To obtain the stated bound, 
we have to show that the normalizer
and the approximation of the sum via 
the integral lead to an error of $O(\log H_d)$.
As the iterates of the exponential flow 
interpolate between~$\log(1/d)$ and $\log \pi_{k|j}$,
we have that~\smash{$\pi_d \leq \exp\paren*{w_{k, j}^{\mathrm{E}}(t)} \leq \max\{1/d, \pi_{k}\}$},
giving the bound~\smash{$1/H_d \leq Z^{\mathrm{E}}_j(t) \le 2$},
so the term associated with the normalizer term is $O(\log H_d)$.
To approximate the double sum by its integral,
we use the first-order Euler--Maclaurin formula:
\[
    \sum_{k=1}^d q(k)
    =
    \int_1^d q(s)\,\dif{s}
    +\frac{q(1)+q(d)}{2}+R,
    \qquad
    |R|\le\frac12\int_1^d|q'(s)|\,\dif{s}.
\]
Since $\abs{q(1)} \le \abs*{q(d) - \int_1^d q'(s) \,\dif{s}}
\leq \abs{q(d)} + \int_1^d|q'(s)|\,\dif{s}$,
this implies
\[
    \biggl|
        \sum_{k=1}^d q(k)-\int_1^d q(s)\,\dif{s}
    \biggr|
    \le |q(d)|+\int_1^d|q'(s)|\,\dif{s}.
\]
Applying it successively in the two coordinates yields
\begin{align*}
    \Delta &= \absbigg{
        \sum_{j=1}^d 
        \sum_{k=1}^d 
        \! F(j, k)
        -
        \int_1^d\!\!\!\int_1^d \! F(j, k)\,\dif{j}\,\dif{k}
    },
    \\
    &\leq \sum_{k=1}^d|F(d,k)|
    +
    \int_1^d\sum_{k=1}^d|\partial_jF(j, k)|\,\dif{j}
    +
    \int_1^d \! |F(j,d)|\,\dif{j}
    +
    \int_1^d\!\!\!\int_1^d \! |\partial_kF(j, k)|\,\dif{k}\,\dif{j}.
\end{align*}
To control the error, we will show the following bounds on $F$ for $j, k\in[1,d]$,
\begin{equation}
\label{eq:asymptotic-kernel-bounds}
    |F(j, k)|
    \le \frac{\log(d)}{jkH_d^2},
    \qquad
    |\partial_j F(j, k)|
    \le \frac{C\log(d)}{j^2kH_d^2},
    \qquad
    |\partial_k F(j, k)|
    \le \frac{C\log(d)}{jk^2H_d^2},
\end{equation}
for an absolute constant $C$.
To establish these bounds, we introduce the shorthand
\begin{gather*}
    z(j, k) \defeq \frac{t}{jk},
    \quad    
    \quad    
    c(k) \defeq \frac{d}{kH_d}-1,
    \quad    
    \quad    
    A(j, k) \defeq 
    1 + c(k)e^{-z(j, k)}.
    \\
    \text{ such that } \quad 
    F(j, k) = \frac{1}{jH_d}\frac{1}{kH_d}\log A(j, k).
\end{gather*}
Note that 
$A(j, k) = \bigl(1-e^{-z(j, k)}\bigr) + e^{-z(j, k)}{d}/\paren{kH_d}$,
a convex combination of $1$ and $d/(kH_d)$,~so
\[
    \frac{1}{H_d} \leq A(j, k)\le d/H_d,
    \qquad
    \abs{\log A(j, k)} \le \log(d).
\]
This proves the bound on $F$.
For the derivatives, direct differentiation gives
\aligns{
    \begin{aligned}
    \partial_j\log A(j, k)&=\frac{h(j, k)}{j},
    \\
    \partial_k\log A(j, k)&=\frac{h(j, k)-g(j, k)}{k},
    \end{aligned}
    \quad \text{ where } \quad 
    \begin{aligned}
    h(j, k) &\defeq \frac{z(j, k)c(k)e^{-z(j, k)}}{1+c(k)e^{-z(j, k)}},
    \\
    g(j, k) &\defeq \frac{(1+c(k))e^{-z(j, k)}}{1+c(k)e^{-z(j, k)}}.
    \end{aligned}
}
We first bound $g(j, k)$.
Since $z(j, k)\ge0$ and $1+c(k)>0$, we can rewrite
\[
    0\le g(j, k)
    =\frac{1+c(k)}{e^{z(j, k)}+c(k)}
    \le1.
\]

To bound $h(j, k)$, note that $c(k)>-1$
and the denominator $1+c(k)e^{-s}$ is positive for $s\ge0$.
Moreover,
the function 
$s\mapsto |c(k)|e^{-s}/(1+c(k)e^{-s})$ is decreasing in $s$ as 
\[
    \partial_s
    \parenbigg{\frac{|c(k)|e^{-s}}{1+c(k)e^{-s}}}
    =-\frac{|c(k)|e^{-s}}{(1+c(k)e^{-s})^2}
    \le0.
\]
Therefore, its integral over $[0,z(j, k)]$ is at least the length of the interval, 
$z(j, k)$, multiplied by its value at the right endpoint. 
This gives the bound
\[
    |h(j, k)|
    = z(j, k)\frac{|c(k)|e^{-z(j, k)}}{1+c(k)e^{-z(j, k)}}
    \le\int_0^{z(j, k)}
    \frac{|c(k)|e^{-s}}{1+c(k)e^{-s}}\,\dif{s}.
\]
To evaluate the integral, observe that
\begin{align*}
    \partial_s \log(1+c(k)e^{-s})
    &= -\frac{c(k)e^{-s}}{1+c(k)e^{-s}}, \quad \text{ and so}
    \\
    \int_0^{z(j, k)} \!\!
    \frac{|c(k)|e^{-s}}{1+c(k)e^{-s}}\,\dif{s}
    &= \left|\log(1+c(k))-\log(1+c(k)e^{-z(j, k)})\right| \\
    &=\left|\log(1+c(k))-\log A(j, k)\right|.
\end{align*}
Finally, as $A(j, k)$ lies between $1$ and $1+c(k)$,
\[
    |h(j, k)|
    \le\left|\log A(j, k)-\log(1+c(k))\right|
    \le|\log(1+c(k))|
    \le\log(d),
\]

We now apply these estimates to the derivatives of $F$.
The product rule gives
\begin{align*}
    \partial_j F(j, k)
    &= -\frac{\log A(j, k)}{j^2kH_d^2}
       +\frac{1}{jkH_d^2}\partial_j\log A(j, k)
     = \frac{h(j, k)-\log A(j, k)}{j^2kH_d^2},\\
    \partial_k F(j, k)
    &= -\frac{\log A(j, k)}{jk^2H_d^2}
       +\frac{1}{jkH_d^2}\partial_k\log A(j, k)
     = \frac{h(j, k)-g(j, k)-\log A(j, k)}{jk^2H_d^2}.
\end{align*}
The bounds above give $|\log A(j, k)|\le\log(d)$,
$|h(j, k)|\le\log(d)$, and $|g(j, k)|\le1$.
Consequently,
\begin{align*}
    |\partial_j F(j, k)|
    &\le
    \frac{2\log(d)}{j^2kH_d^2}
    \le \frac{C\log(d)}{j^2kH_d^2},\\
    |\partial_k F(j, k)|
    &\le
    \frac{2\log(d)+1}{jk^2H_d^2}
    \le \frac{C\log(d)}{jk^2H_d^2},
\end{align*}
for an absolute constant $C$.
Together with the previously established bound on $|F(j, k)|$,
this proves~\Cref{eq:asymptotic-kernel-bounds},
and the error in approximating the sum by an integral is at most
\[
    \Delta \leq
    \frac{\log(d)}{dH_d}
    +\frac{C\log(d)}{H_d}
    +\frac{\log^2(d)}{dH_d^2}
    +\frac{C\log^2(d)}{H_d^2}
    =O(1).
    \qedhere
\]
\end{proof}

\subsubsection{Limit of the rescaled integral}

We can now prove the asymptotic limit of the relative loss gap.
Defining the integral $I_d$ 
as the integral version of the relative loss gap, 
\aligns{
    I_d(t)
    &\defeq
    \frac{2}{\log(d)}
    \int_1^d\!\!\int_1^d\!
    \frac{1}{j H_d}
    \frac{1}{k H_d}
    \log\left(
        1+\paren{\frac{d}{k H_d}-1}\exp\paren{-\frac{t}{j k}}
    \right)
    \dif{k} \dif{j},
}
We have that 
the relative error under gradient descent $r(\mW(t))$,
gradient flow $r(\mW^{\mathrm{F}}(t))$,
exponential flow $r(\mW^{\mathrm{E}}(t))$
and the integral~$I_d$ 
are all off by $O(\log\log d/\log d)$
by \Cref{th:flow_approx,lem:equivalence_softmax_exp,prop:euler}.
We can now compute a closed-form solution 
for the asymptotic behavior of the integral $I_d$,
and establish its limit.

\ThmGfLimit*
\begin{proof}[Proof of \Cref{thm:gf_limit}]
    Applying the change of variables described in the main text
    and using the time scaling $t = d^\tau$,
    we obtain:
    \begin{equation*}
        I_d(d^\tau) = \left(\frac{\log(d)}{H_d}\right)^2
        \int_{0}^{1} \int_{0}^{1} 
        \underbrace{ \frac{2}{\log(d)} \log \left( 1 - e^{-d^{\tau - u -v}} + e^{-d^{\tau - u -v}} \frac{d^{1-v}}{H_d} \right) }_{:= f_d(u,v)} \dif{u} \, \dif{v}.
    \end{equation*}
    The prefactor $\paren{\log(d)/H_d}^2$ tends to one.
    We analyze the pointwise limit of the integrand~$f_d(u,v)$ as~$d \to \infty$ 
    in two distinct regimes:

    \textbf{Case 1: $\tau > u + v$.} 
    In this region, $\tau - u - v > 0$, 
    meaning $d^{\tau - u - v} \to +\infty$ as $d \to \infty$, and
    \begin{equation*}
        \lim_{d \to \infty} f_d(u,v) = \lim_{d \to \infty} \frac{2}{\log(d)} \log(1) = 0.
    \end{equation*}

    \textbf{Case 2: $\tau < u + v$.} 
    Here, $\tau - u - v < 0$ implies $d^{\tau - u - v} \to 0$ 
    and $e^{-d^{\tau - u - v}} \to 1$. 
    Because~{$v < 1$}, 
    the term proportional to $d^{1-v}$ dominates inside the logarithm. 
    We can factorize the argument as:
    \begin{equation*}
        1 - e^{-d^{\tau - u -v}} + e^{-d^{\tau - u -v}} \frac{d^{1-v}}{H_d} = \frac{d^{1-v}}{H_d} \big(1 + o(1)\big).
    \end{equation*}
    Taking the logarithm of this dominant term yields:
    \begin{align*}
        \log \left( \frac{d^{1-v}}{H_d} \big(1 + o(1)\big) \right) 
        &= \log\left(d^{1-v}\right) - \log(H_d) + \log\big(1 + o(1)\big) \\
        &= (1-v)\log(d) + O(\log \log d).
    \end{align*}
    Multiplying by the global prefactor ${2}/{\log(d)}$, the limit of the integrand becomes:
    \begin{equation*}
        \lim_{d \to \infty} f_d(u,v) = \lim_{d \to \infty} \frac{2}{\log(d)} \Big[ (1-v)\log(d) - O(\log \log d) \Big] = 2(1-v).
    \end{equation*}
    Since the integrand is bounded across the domain $[0,1]^2$, we use the dominated convergence theorem to interchange the limit and the double integral:
    \begin{align*}
        \lim_{d \to \infty} I_d 
        = \int_{0}^{1} \! \int_{0}^{1} \lim_{d \to \infty} f_d(u,v) \, \dif{u} \, \dif{v} 
        = \iint_{\tau < u + v} 2(1-v) \, \dif{u} \, \dif{v}.
        \tag*{\qedhere}
    \end{align*}
\end{proof}

\subsection{Sequential learning}
\label{apx:sequential-learning}

This section extends the argument 
to show that the learning occurs sequentially over the input words.
\PropSequentialLearning*
\begin{proof}[Proof of \Cref{prop:sequential-learning}]
For a fixed log-rank $u \in (0,1)$, 
consider the input word $j = \floor{d^{u}}$ with log-rank $\tilde u = {\log(j)}/{\log(d)} \to u$
as $d\to\infty$.
We can apply \Cref{thm:loss_bound}
for the $j$th column scales as $\eta \pi_j = \eta/(d^{u}H_d) = O(\log(d)/d^{u})$,
and \Cref{lem:equivalence_softmax_exp} lets us replace the gradient flow by the exponential flow.
We may replace the exact trajectory of column $j$ by the decoupled exponential flow, omitting the~$\log Z^{\mathrm{E}}_j$ term.
This yields the additive approximation:
\[
    r_j(\mW(t)) = \frac{2}{\log(d)} \sum_{k=1}^d \frac{1}{k H_d} \log\left( 1 - e^{-\frac{t}{jk}} + e^{-\frac{t}{jk}} \frac{d}{k H_d} \right)+o(1),
\]
Applying the 1D Euler--Maclaurin formula to this sum,
following the same steps as in \Cref{prop:euler},
and setting the timescale~$t = d^\tau$ 
and the continuous variable~$k = d^v$~(with~$\dif{k} = \log(d) d^v \dif{v}$), 
the sum transforms into an integral over $v \in [0,1]$:
\[
    r_j(\mW(\floor{d^\tau})) = \int_0^1 \frac{2}{\log(d)} \log\left( 1 - e^{-d^{\tau - \tilde u - v}} + e^{-d^{\tau - \tilde u - v}} \frac{d^{1-v}}{H_d} \right) \dif{v}+o(1).
\]
As in the proof of \Cref{thm:gf_limit}, 
the integrand converges pointwise as $d \to \infty$. 
When $\tau < u + v$, 
the exponential $\exp\paren{-d^{\tau - \tilde u - v}} \to 1$, 
and the term ${d^{1-v}}/{H_d}$ dominates the argument of the logarithm, 
yielding $({2}/{\log(d)}) (1-v)\log(d) = 2(1-v)$. 
When $\tau > u + v$, the argument of the logarithm tends to $1$, 
yielding $0$. 
Thus, the entire integrand converges pointwise 
to $2(1-v)\mathbf{1}_{\{\tau < u + v\}}$. 

Since the integrand is globally bounded, 
we apply the dominated convergence theorem:
\[
    \lim_{d \to \infty} r_j(\mW(\floor{d^\tau})) = \int_0^1 2(1-v)\mathbf{1}_{\{\tau < u + v\}} \, \dif{v} = 2 \int_{\min\{1,\max\{0,\tau-u\}\}}^1 (1-v) \, \dif{v}.
\]
Evaluating this final integral exactly gives:
\[
    \lim_{d \to \infty} r_j(\mW(\floor{d^\tau})) = \bigl(1 - \max(0, \tau - u)\bigr)^2 \mathbf{1}_{\{\tau - u \le 1\}}. \qedhere
\]
\end{proof}